\documentclass{article}
\usepackage[T1]{fontenc}
\usepackage{iclr2027_conference,times}
\usepackage{amsmath,amssymb,amsthm}
\usepackage{graphicx}
\usepackage{booktabs}
\usepackage{multirow}
\usepackage{xcolor}
\usepackage{tikz}
\usepackage{pgfplots}
\pgfplotsset{compat=1.17}
\usepackage{subcaption}
\usepackage{mathtools}
\usepackage{makecell}
\usepackage{url}
\usepackage{hyperref}
\usepackage{booktabs}
\usepackage{arydshln}
\newcommand{\hl}[1]{\textcolor{teal}{\textbf{\boldmath #1}}}
\newcommand{\inlineeq}[1]{(\refstepcounter{equation}\theequation\label{#1})}
\newtheorem{proposition}{Proposition}
\newtheorem{lemma}{Lemma}

\newtheorem{corollary}{Corollary}

\newcommand{\Lmax}{L_{\max}}
\newcommand{\Ang}{\text{\AA}}
\newcommand{\Shard}{S_{\mathrm{hard}}}
\newcommand{\eV}{\mathrm{eV}}

\iclrfinalcopy

\definecolor{colOurs}{HTML}{d62728}
\definecolor{colESEN}{HTML}{1f77b4}
\definecolor{colAllSc}{HTML}{2ca02c}

\title{Distance-Dependent Angular Resolution\\
for Equivariant Interatomic Potentials}

\author{
    Ansar Khangeldin*, Gergo Ignacz*, Bernard Ghanem\\[4pt]
    \normalfont King Abdullah University of Science and Technology (KAUST)\\[4pt]
    \normalfont\small\textsuperscript{*}Equal contribution.
}

\makeatletter
\renewcommand{\@maketitle}{
    \vbox{
        \hsize\textwidth \centering
        {\LARGE\scshape \@title\par}
        \vskip 0.25in
        {\large
        \begin{tabular}{c}
            \bfseries\@author
        \end{tabular}\par}
        \vskip 0.3in
    }
}
\makeatother

\begin{document}

\maketitle
\fancyhead{}
\renewcommand{\headrulewidth}{0pt}

\begin{abstract}
Equivariant machine-learned interatomic potentials (MLIPs) typically use the same angular resolution on every edge, regardless of interatomic distance. We introduce radial gates with learnable cutoff radii that adapt angular resolution to interatomic distance within each message-passing block. We further introduce a band mixture-of-experts (Band-MoE) that uses these learned radial cutoffs to route edges deterministically to parameter-sharing experts with different maximum retained degrees. Separately, we also show that a reflection-symmetric simplification of the edge-frame operator can lead to 25.9\% parameter reduction. We reach $2.10\times$ batched inference speedup with 50\% training memory reduction, while maintaining accuracy close to the noise thresholds for forces and energy at maximum angular degree of 4. We show that at higher angular degree ($\Lmax=6$), our method outperforms the baseline model by $2.83\%$ on forces while having the same inference throughput. We evaluate the method on the OMol25 and the OMat24 datasets. We show that Band-MoE and the learnable radial cutoff methodologies are also applicable to other MLIPs.
\end{abstract}

\section{Introduction}
\label{sec:intro}
Machine-learned interatomic potentials (MLIPs) predict energies and forces from atomic configurations and replace density functional theory (DFT) calculations in molecular dynamics (MD) and geometry optimization, when a DFT calculation at every step is too expensive. Most current MLIPs are equivariant: their features transform under rotations as irreducible representations indexed by the spherical-harmonic degree $\ell$ up to a global maximum degree $\Lmax$ \citep{thomas2018tfn,batzner2022nequip,batatia2022mace,passaro2023escn}. Throughout this work, the maximum retained degree of an edge, $k_e$, is the highest degree $\ell$ evaluated on that edge; every degree above $k_e$ is exactly zero there. The angular resolution of a feature is the finest angular variation its retained degrees can represent, and is therefore set by the highest degree the feature retains.

\begin{figure}[t]
    \centering
    \includegraphics[width=1.0\linewidth]{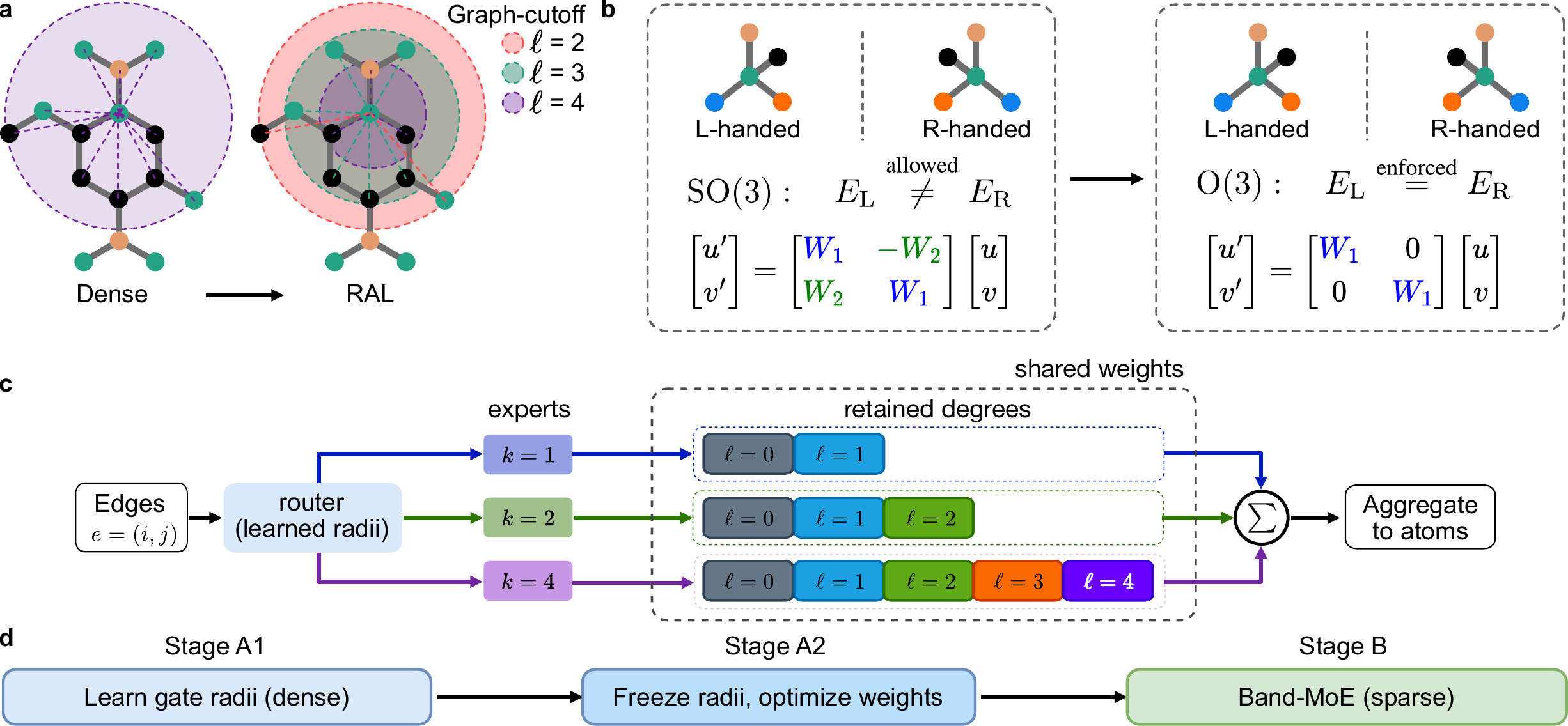}
    \caption{Range-adaptive $\Lmax$ (RAL). \textbf{(a)} Dense $\Lmax$ against RAL: the dense model evaluates degrees $\ell=0,\ldots,4$ on every edge, while RAL assigns each degree a gate radius. \textbf{(b)} Reflection-symmetric restriction. \textbf{(c)} Band-MoE: the band boundaries assign each edge to one degree-$k$ operator, and the operators use nested slices of one weight set. \textbf{(d)} Staged training: Stage A1 learns weights and gate radii with the masked computation, Stage A2 freezes the gate radii, and Stage B trains through Band-MoE.}
\label{fig:method}
\end{figure}

In popular MLIP methods including NequIP, Allegro, MACE, eSCN, EquiformerV2, and UMA \citep{batzner2022nequip,musaelian2023allegro,batatia2022mace,passaro2023escn,liao2024equiformerv2,wood2025uma}, $\Lmax$ is a global setting. So, every edge uses the same maximum retained degree regardless of its length (Figure \ref{fig:method}a). Raising $\Lmax$ increases both the number of features and the size of the linear maps between degrees. At $\Lmax=4$, the edgewise computation accounts for $89.5\%$ of a forward pass of eSEN backbone at $6500$ atoms (Appendix~\ref{app:cost}). Lowering the maximum retained degree of an edge according to its length could therefore lower both the computational and memory cost, provided that the reduction preserves equivariance and introduces no discontinuity in the potential-energy surface (Figure \ref{fig:method}a).

Our work is motivated based on the distance dependent electrostatic multipole expansion of the electrostatic potential \citep{jackson1999classical}. In the multipole expansion of the electrostatic potential of a localized charge distribution, the degree-$\ell$ term decays as $r^{-(\ell+1)}$:
\begin{equation}
\Phi(\mathbf{x}) = \frac{1}{4\pi\epsilon_0} \sum_{\ell=0}^{\infty} \sum_{m=-\ell}^{\ell} \frac{4\pi}{2\ell+1} q_{\ell m} \frac{Y_{\ell m}(\theta, \phi)}{r^{\ell+1}},
\label{eq:potential}
\end{equation}
where $Y_{\ell m}$ denotes the spherical harmonics of degree $\ell$ and order $m$ with polar angle $\theta$ and azimuthal angle $\phi$, $q_{\ell m}$ denotes the multipole moments of the source charge distribution, $r$ denotes the distance from the source, and $\epsilon_0$ denotes the vacuum permittivity. Spherical harmonics' based equivariant MLIPs \citep{passaro2023escn,fu2025esen} build their feature set similarly to the electrostatic multipole expansion, but they are usually not enforced to represent the physical charge moments or decay. The shared angular structure between equivariant MLIPs and the multipole expansion motivates our hypothesis that less angular resolution would suffice between distant atoms. Currently, there is no equivariant MLIP that lowers the maximum retained degree of an edge by its length. Concretely, we hypothesize that: (i) training assigns shorter useful ranges to higher degrees and (ii) the force mean absolute error (MAE) of a model with such ranges stays within the noise of the dense model.

In this work, we introduce range-adaptive $\Lmax$ (RAL). In RAL, each message-passing block learns one gate radius per nonzero degree (Figure~\ref{fig:method}a). A radial gate multiplies the degree-$\ell$ features and becomes exactly zero beyond this radius. A mean-gate penalty encourages smaller gate radii. We also introduce a band mixture-of-experts (Band-MoE, Figure \ref{fig:method}c), which groups edges by their maximum retained degree and evaluates each group with the degree-$k$ operator, the edge operator restricted to degrees $0$ to $k$. We combine these methods through staged training (Figure~\ref{fig:method}d). Our contributions are as follows:
\begin{itemize}
    \item \textbf{RAL.} Each block learns one gate radius per degree; a twice continuously differentiable radial gate sets the degree-$\ell$ features to zero beyond it, so the maximum retained degree of an edge depends on its length.
    \item \textbf{Band-MoE.} Learned radial ranges define a smooth routing function over reduced-degree operators that share one parameter set. After conversion from the gated model, training resumes with reduced edgewise cost.
    \item \textbf{Reflection-symmetric restriction.} We impose reflection symmetry on the eSCN edge-frame operator by removing its imaginary weights (Figure \ref{fig:method}b), which makes the message passing operations $\mathrm{O}(2)$-equivariant. The $\mathrm{O}(2)$ message operations use $25.9\%$ fewer parameters and increase the energy and force accuracy on OMol25 and force accuracy on the OMat24 datasets, while simultaneously increasing throughput through faster edge computations.
\end{itemize}

\section{Related work}
\label{sec:related}

\paragraph{Efficiency of MLIPs.}
Equivariant MLIPs reach lower energy and force errors than non-equivariant MLIPs on common molecular benchmarks but usually have slower training and inference speed \citep{elhag2026transip}. In catalyst \citep{chandrasekhar2026catalystagent}, pharmaceutical or material discovery \citep{lee2026simmof}, MLIPs can replace expensive DFT calculations with a cost that is orders of magnitude lower than DFT \citep{kang2026mlipbench}. Therefore, a faster MLIP directly expedites these discovery applications. For example, replacing the e3nn operations of MACE by cuEquivariance resulted in significant training time reduction \citep{benoit2025speedmace}. Faster Clebsch-Gordan tensor products \citep{bochkarev2026fastcg,xie2026vectorharmonics}, relaxed equivariance \citep{qu2026allscaip}, and architectures without Clebsch-Gordan products \citep{aykent2025gotennet} lower the cost per tensor product, while other approaches reduce the overall cost of the model \citep{li2025lightpfp,kavanagh2026fastnequip}. In the same spirit, our proposed RAL lowers the maximum retained degree for each edge.

\paragraph{Angular resolution and operator cost.}
NequIP, MACE, and EquiformerV2 use features of every degree up to $\Lmax$ \citep{batzner2022nequip,batatia2022mace,liao2024equiformerv2}. eSCN reduces the cost of angular mixing from $O((\Lmax)^6)$ to $O((\Lmax)^3)$ by rotating each edge into its own frame, where the $\mathrm{SO}(3)$ convolution becomes an $\mathrm{SO}(2)$ convolution \citep{passaro2023escn}, and eSEN builds its blocks on this convolution \citep{fu2025esen}. Gaunt tensor products offer another operator construction \citep{luo2024gaunt}. In contrast, RAL retains the $\mathrm{SO}(2)$ convolution and global $\Lmax$, but uses learned gate radii to reduce the maximum retained degree for each edge (Figure \ref{fig:method}a).

\paragraph{Conditional computation.}
Sparse mixtures of experts allocate computation according to the input \citep{jacobs1991taskdecomp,jacobs1991adaptivemoe,eigen2013deepmoe,masoudnia2014surveymoe,shazeer2017moe}. UMA uses a mixture of linear experts, where system-level routing combines same-shaped expert weights before the forward pass \citep{wood2025uma}. Expert routing has been applied to UMA \citep{liu2026elementwisemoe}, to Allegro \citep{nascimento2026spatialmoe}, and to other attention-based MLIPs \citep{zhou2026billionmoe}. For a comparison on different mixture of experts in MLIPs applications see \citet{liu2026elementwisemoe}. In our proposed Band-MoE, the experts are the degree-$k$ operators of one parameter set, and the router compares the edge length with the learned gate radii, so Band-MoE lowers the computational cost on the edges without adding capacity.

\paragraph{Reflection symmetry in edge frames.}
Equivariance to the full orthogonal group $\mathrm{O}(3)$, including parity, is standard in Clebsch--Gordan tensor-product MLIPs such as NequIP, Allegro, and MACE \citep{batzner2022nequip,musaelian2023allegro,batatia2022mace}, whereas eSCN-style edge-frame convolutions are only $\mathrm{SO}(3)$-equivariant \citep{passaro2023escn}. A concurrent work derives the real-valued weight constraint for natural-parity edge convolutions and a general local-$\mathrm{O}(2)$ formulation \citep{xu2026tece,xu2026o2frames}. Our reflection-symmetric restriction turns the $\mathrm{SO}(2)$ message operations into $\mathrm{O}(2)$-equivariant message passing while still retaining the fast eSCN rotation edge-frame computation (Figure \ref{fig:method}b).

\section{Method}
\label{sec:method}
\subsection{Backbone and staged training}
\label{sec:background}

We build our RAL (Figure \ref{fig:method}c) MLIP on the eSEN-base architecture \citep{fu2025esen}, using an adapted version of FAIRChem's UMA backbone \citep{wood2025uma} with the eSCN message passing block \citep{passaro2023escn}. We use a three-stage training pipeline (Figure~\ref{fig:method}d). Stage A1 (Figure \ref{fig:method}d) learns the gate radii and the weights with the masked computation. Stage A2 (Figure \ref{fig:method}d) freezes the gate radii and continues training the weights with the masked computation, so that Stage B starts from weights adapted to the frozen radii; Stages A1 and A2 together occupy a relatively small fraction of the training budget, with Stage B accounting for the remaining steps. The allocation across stages and its ablation are detailed in Appendix~\ref{app:ablations_phaseshare}.

The eSCN message-passing uses $\mathrm{SO}(2)$ edge-frame convolution \citep{passaro2023escn}, where atom $i$ carries features $x_i\in\mathbb{R}^{D\times C}$ and $D=(\Lmax+1)^2$ is the number of spherical-harmonic coefficients and $C$ is the channel count. For edge $(i,j)$, a block-diagonal Wigner-$D$ matrix rotates the features into the edge frame, where the $\mathrm{SO}(3)$ convolution reduces to an $\mathrm{SO}(2)$ convolution. Two $\mathrm{SO}(2)$ mixing operations, separated by a gated nonlinearity, form the message. Our modifications operate within this edgewise computation (Figure \ref{fig:radii_panels}a) and the main difference between the small eSEN and our RAL model is that we use $\Lmax=4$ and $8$ rather than $2$. First, the reflection-symmetric restriction halves the number of $m>0$ mixing weights (Section~\ref{sec:method1}). Second, the radial gates multiply the degree-resolved features after the forward rotation, after each mixing operation, and before the inverse rotation (Section~\ref{sec:method2}). Third, Band-MoE (Fig~\ref{fig:method}c-d) replaces the masked computation in Stage B, after the gate radii are frozen (Section~\ref{sec:twophase}). RAL, Band-MoE and the reflection symmetry restriction are compatible with both direct force and conservative force prediction training. In direct force prediction, the model has separate output heads for energy and force predictions. In conservative force prediction, the model has a single energy head and force is calculated by differentiating the energy with respect to atomic position by $\mathbf{F}_i = -\partial E / \partial \mathbf{r}_i$; where $\mathbf{r}_i$ are the atomic positions.

An edge with maximum retained degree $k$ has $(k+1)^2$ spherical-harmonic coefficients per channel, and its $\mathrm{SO}(2)$ mixing cost scales as $\sum_{m=0}^{k}(k-m+1)^2C^2$, which leads to the cost model:
$\mathrm{cost}(k) \propto (k+1)^3$~\inlineeq{eq:cost}.
Refer to Appendix~\ref{app:cost} for the derivation, the runtime attribution, and the masking overhead.

\subsection{Reflection symmetry restriction}
\label{sec:method1}

For each order $m>0$, the edge-frame operator applies the complex map $W_1+iW_2$ to the paired real spherical-harmonic components $(x_{+m}, x_{-m})$; this map is the general linear map that commutes with rotations about the edge axis. The stabilizer of the edge axis in $\mathrm{O}(3)$ is $\mathrm{O}(2)$, which adds the mirrors through planes containing the axis. Such a mirror maps $(x_{+m}, x_{-m}) \mapsto (x_{+m},-x_{-m})$, and commuting with it forces $W_2=0$. We therefore delete $W_2$ and apply the same real matrix $W_1$ to both components, which halves the number of $m>0$ edge weights at an unchanged channel count (Figure \ref{fig:method}b). The resulting backbone is $\mathrm{O}(3)$-equivariant with $\mathrm{O}(2)$ edge messages. TECE uses the same restriction, but its architecture is not fully $\mathrm{O}(3)$-equivariant \citep{xu2026tece} as it retains complex-valued weights in certain $\mathrm{SO}(2)$ layers. While the $\mathrm{SO}(3)$ flexibility might improve in-domain accuracy, it relies on data-driven learning rather than structural constraints to handle reflection. However, mirror-image (chiral pairs) configurations differ in energy only through parity-violating weak interaction, at a scale of approximately $10^{-11}$ J mol$^{-1}$ for organic molecules \citep{Quack2022violation}, which is $12$ to $15$ orders of magnitude below DFT and MLIP energy errors. This chemical domain knowledge inspires us and many other MLIP designs to enforce reflection symmetry for chiral configurations \citep{batzner2022nequip,musaelian2023allegro,batatia2022mace}.

\subsection{Radial gates and training objective}
\label{sec:method2}

We keep $\Lmax$ as a fixed upper bound and make the contribution of each degree depend on the edge length. In message-passing block $b$, a radial gate multiplies the degree-$\ell$ features. We use the quintic smoothstep function \citep{perlin2002improvingnoise}, which reaches exactly zero at a trainable gate radius $R_\ell^{(b)}$ over a fixed transition width $w_\ell>0$. With the block index suppressed, the radial gate $g_\ell(r)$ on an edge of length $r$ is:
\begin{equation}
g_\ell(r) \;=\; \sigma_5\!\left(t\right),\qquad
t = \mathrm{clamp}\!\left(\frac{R_\ell - r}{w_\ell},\,0,\,1\right),\qquad
\sigma_5(t) = 6t^5 - 15t^4 + 10t^3 ,
\label{eq:gate}
\end{equation}
where $\sigma_5$ denotes the quintic smoothstep polynomial which is the special case of polynomial envelope function described in DimeNet \citep{gasteiger2022dimnet} and $t$ the normalized distance. We keep $g_0(r)\equiv1$. The radial gate equals one for $r\le R_\ell-w_\ell$ and zero for $r\ge R_\ell$, and its first two derivatives vanish at both transition boundaries, so the gate introduces no discontinuity into the forces or their first derivatives. Because the edge length is rotation-invariant and the gate multiplies all components of the degree-$\ell$ features, radial gating commutes with rotations (Corollary~\ref{cor:radial_gate}, Appendix~\ref{app:proofs}). A twice continuously differentiable potential-energy surface also requires the same smoothness of the remaining network operations and of the graph construction, which gate smoothness alone does not establish.

The gate radii are learned independently, without an ordering constraint across degrees (Appendix~\ref{app:radii}). In the final configuration, the effective gate radius of degree $\ell$ is $\max(R_\ell, r^{\text{floor}}_\ell)$ with the radius floor $r^{\text{floor}}=[6.5,0,0,0]\,\Ang$, and the transition widths are $w=[0.5,2,2,2]\,\Ang$, so the dipole gate equals one throughout the $6\,\Ang$ graph cutoff. Refer to Appendix~\ref{app:ablations} for the ablations of the dipole penalty and the transition widths.

We add a degree-weighted mean-gate penalty to the weighted sum of the energy and force losses $\mathcal{L}_{\text{EF}}$:
\begin{equation}
\mathcal{L} \;=\; \mathcal{L}_{\text{EF}} \;+\; \gamma(s) \sum_{\ell=1}^{\Lmax}
\lambda_\ell \cdot \frac{1}{|B|}\sum_{b \in B}
\mathbb{E}_{e}\big[g^{(b)}_\ell(r_e)\big],
\label{eq:sparsity}
\end{equation}
where $B$ denotes the set of message-passing blocks, $\mathbb{E}_e$ the expectation value over the edges of a batch, $\lambda_\ell$ the penalty weight of degree $\ell$, and $\gamma(s)$ a schedule of the training step $s$ that rises linearly from zero to one over the first $3000$ steps of the $400$k runs, the first $2000$ steps of the $102$M run, and the first $1000$ steps of the $4$M runs (Table~\ref{tab:hparams}).

\subsection{Band-MoE}
\label{sec:twophase}
Radial gating saves computation only if the model skips the operations on inactive degrees. Throughout this work, a degree is active on an edge if its gate value is nonzero, and the maximum retained degree $k_e$ of edge $e$ refers to the largest $k$ such that degrees $1$ to $k$ are all active. Edges with the same $k_e$ can be evaluated with the degree-$k_e$ operator, which uses the corresponding slices of the full weights. When the active degrees form the set $\{0,\dots,k_e\}$, masking the inactive degrees after every operation and evaluating the degree-$k_e$ operator give the same outputs and gradients (Proposition~\ref{prop:exact}, Appendix~\ref{app:proofs}); this masking-reduction equivalence assumes the degree-diagonal gated nonlinearity of eSEN. If a gate radius increases with degree within a block, the active set is not contiguous, and the degree-$k_e$ operator discards active degrees (Appendix~\ref{app:gateshape}).

Band-MoE deploys the degree-$k$ operators as experts (Figure \ref{fig:method}c). For $\Lmax=4$, the experts have maximum degrees $1$, $2$, and $4$, and the band boundaries are the gate radii averaged over blocks $R_2$ and $R_3$ learned in Stage A1 (Fig~\ref{fig:method}d); for $\Lmax=2$ and $\Lmax=8$, the experts have maximum degrees $\{1,2\}$ and $\{1,2,4,8\}$. A twice continuously differentiable partition of unity with a transition width of $0.15\,\Ang$ assigns each edge to one expert, or to two experts inside a transition window, so the energy stays twice continuously differentiable in the positions. 
At the start of Stage B, Band-MoE replaces the radial gates with a smooth partition of unity over the experts. This replacement changes the model output, so Stage B trains through the deployed computation.

\section{Experimental setup}
\label{sec:setup}

For OMol25, we train on the first $400$k structures of its $4$M training split, the $4$M split, and the $102$M split, and evaluate on its $2.76$M validation structures \citep{levine2025omol25}. For OMat24, we use its $1.01$M training structures and validation structures \citep{barrosoluque2024omat24}.

As a baseline, we use a custom eSEN-like model with $\Lmax=m_{max}=4$ with four layers, using the original eSCN $\mathrm{SO}(2)$ edge convolution \citep{fu2025esen}. We use the eSEN model as a baseline because it is currently the state-of-the art model on the OMol25 benchmark. We compare this dense $\mathrm{SO}(2)$ eSEN model to our dense $\mathrm{O}(2)$ variant to study the effect of the reflection symmetry. We further analyze the effect of RAL and BandMoE compared directly to the dense $\mathrm{SO}(2)$ eSEN model and our eSEN $\mathrm{O}(2)$ variant as well to study the speed--accuracy tradeoff. We also evaluate officially released MLIPs from other architectures that were trained either solely on OMol25 or on datasets that include OMol25. These models include eSEN-sm-d, eSEN-sm-cons, eSEN-md-d \citep{fu2025esen}; UMA-m-1.1, UMA-s-1.1, UMA-s-1.2.1 \citep{wood2025uma}; MACE-omol-0-XL, MACE-POLAR-1-M \citep{batatia2026macepolar}; and AllScAIP-md-d, AllScAIP-md-cons \citep{qu2026allscaip} pretrained models. We use each models force prediction according to their original setting (d: direct, cons: conservative force head). Within each comparison, the data, seed, step count, hardware, maximum atoms per GPU batch, learning rate, and activation checkpointing are matched. Training uses distributed data parallelism and BF16. Architecture settings, training hardware, and hyperparameters are listed in Appendix~\ref{app:hparams}. We report energy MAE in $\text{m}\eV$/atom and force MAE in $\text{m}\eV/\Ang$. Throughout this work, the noise thresholds refer to single-run differences exceeding the variation measured across five seeds of the dense $\mathrm{O}(3)$ model trained on $400$k structures: $2.6\%$ for force MAE and $7.9\%$ for energy MAE per atom (Appendix~\ref{app:energy_noise}). Forward inference is timed in FP32 on one NVIDIA H200 using batches of $6500$ atoms of validation geometry, unless stated otherwise. Forward speedup is the throughput of RAL divided by that of the dense model with the same GPU and training parameters.

\textbf{MD simulations}. The NVT MD simulations run at constant temperature for $50$\,ps with a Langevin thermostat and a $1$\,fs time step, starting from the first frame of each MD22 reference trajectory. From each trajectory we computed the distribution of all interatomic distances and compared it with the ground truth distribution of the MD22 \textit{ab initio} trajectories (more details in Appendix~\ref{app:mol_dynamics}). The NVE MD simulations run in the microcanonical ensemble similarly to the literature examples \citep{fu2025esen, qu2026allscaip, wood2025uma,bigi2025darkside}. In NVE the number of particles, volume and energy are constant and the dynamics conserve the total energy. Each molecule was equilibrated for $5$\,ps with a Langevin thermostat at $2000$\,K and then propagated without a thermostat for $100$\,ps with the velocity-Verlet integrator \citep{Hairer_Lubich_Wanner_2003} at a time step of $0.5$\,fs. A trajectory was marked as failed if two atoms approached closer than $0.5\Ang$ or the kinetic temperature exceeded $10{,}000$\,K (more details in Appendix~\ref{app:mol_dynamics}). The six OMol25 molecules are displayed in the Appendix Figure \ref{fig:omol_molecules}.

\section{Results}
\label{sec:results}

\begin{figure}[t]
    \centering
    \includegraphics[width=\linewidth]{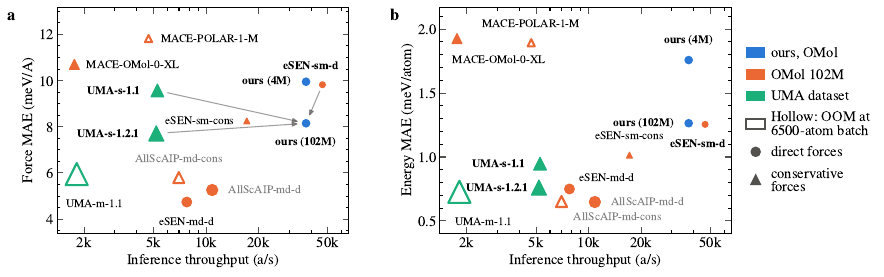}
    \caption{\textbf{(a)} Force MAE against inference throughput. \textbf{(b)} Energy MAE against inference throughput. Both panels show results of the $12$ models on the OMol25 validation split. Arrows shows the RAL improvement compared to similarly sized models. Marker area is proportional to the parameter count.  Throughput is measured on one NVIDIA H200 with batches of $6500$ atoms; UMA-m-1.1 was evaluated on $1000$ atoms per GPU, AllScAIP-md-cons and MACE-POLAR-1-M with a maximum batch size of $4000$ atoms, the largest batches that fit in memory (Appendix~\ref{app:oom_study}). All released models were run with their default published inference settings, unmodified. 
    }
    \label{fig:accuracy_vs_speed}
\end{figure}

Figure~\ref{fig:accuracy_vs_speed} shows the force MAE against inference throughput across $12$ models. RAL trained on the $102$M OMol25 split sits on the speed--accuracy Pareto front. The three equivariant MLIP models that are closest to the scale of our models are UMA-s-1.1, UMA-s-1.2.1, and eSEN-sm-d. RAL reaches $14.8\%$ lower force MAE than UMA-s-1.1 at $7.1\times$ its throughput, and is $5.7\%$ less accurate than UMA-s-1.2.1 at $7.2\times$ its throughput.Both UMA models has lower energy MAE. eSEN-sm-d is slightly faster than our model but has $20\%$ higher force MAE. Applying RAL on the scale of larger models such as UMA-m-1.1, eSEN-md-d or AllScAIP, could further reduce their inference cost, although the resulting speed-accuracy tradeoff is yet to be evaluated. These large models are deeper and wider than our RAL-trained model; therefore, they have better energy and force MAEs. For an inference speed comparison using optimized model-specific configurations, see Appendix~\ref{app:optim_inference}.

\begin{table}
\centering
\caption{RAL against dense models with $\Lmax=4$ on the $4$M and $102$M OMol25 subsets ($200$k steps) and the $1$M OMat24 training split ($60$k steps). Reflection-symmetric restrictions are denoted with ($\mathrm{O}(3)$) or without ($\mathrm{SO}(3)$). Force MAE in meV/\Ang, energy MAE in meV/atom, throughput in atoms/s. $\Delta$ is relative to the dense model in the same pair. Forward speedup is relative to the dense model.}
\label{tab:main}
\resizebox{\textwidth}{!}{%
\begin{tabular}{lcrcrrrr}
\toprule
model & symmetry & throughput & fw. speedup & $F$ MAE & $\Delta F$ (\%) & $E$ MAE & $\Delta E$ (\%) \\

\midrule
\multicolumn{8}{l}{OMol25 4M (a): effect of RAL and reflection symmetry, direct force head} \\
\midrule

dense baseline & $\mathrm{SO}(3)$ & 22.9k & -- & 10.276 & -- & 1.749 & -- \\
dense  & $\mathrm{O}(3)$ & 29.4k & $1.28\times$  & 10.250 & $-0.25$ & 1.727 & $-1.26$ \\
RAL & $\mathrm{O}(3)$ & 48.2k & $2.10\times$ & 10.503 & $+2.21$ & 1.763 & $+0.81$ \\

\midrule
\multicolumn{8}{l}{OMol25 102M (b): direct force head} \\
\midrule

dense  & $\mathrm{O}(3)$ & 29.4k & -- & 8.267 & -- & 1.246 & -- \\
RAL & $\mathrm{O}(3)$ & 48.2k & $1.64\times$ & 8.551 & $+3.44$ & 1.271 & $+2.01$ \\

\midrule
\multicolumn{8}{l}{OMol25 4M (c): conservative force head, 400k steps} \\
\midrule

dense  & $\mathrm{O}(3)$ & 11.4k & -- & 9.058 & -- & 1.490 & -- \\
RAL & $\mathrm{O}(3)$ & 18.7k & $1.64\times$ & 9.607 & $+6.06$ & 1.602 & $+7.52$ \\

\midrule
\multicolumn{8}{l}{OMat24 1M (d): direct force head} \\
\midrule

dense  & $\mathrm{SO}(3)$ & 30.1k & -- & 81.371 & -- & 15.91 & -- \\
RAL & $\mathrm{O}(3)$ & 48.9k & $1.62\times$ & 79.267 & $-2.59$ & 16.05 & $+0.9$ \\

\bottomrule
\end{tabular}%
}
\end{table}

Table~\ref{tab:main} compares the components against the dense baseline. RAL with reflection symmetry restriction run $2.10\times$ faster than the dense baseline at $2.21\%$ force MAE (energy MAE $+0.81\%$). On the $102$M OMol25 split, RAL showed a similar trend, with $3.44\%$ higher force MAE and $2.01\%$ higher energy MAE than the dense model (panel b). On OMat24, RAL with direct force prediction achieved a $1.62\times$ forward speedup, with force MAE decreasing by $2.59\%$ and energy MAE increasing by $0.9\%$. 
Using the conservative force head, RAL reached a similar forward speedup of $1.64\times$ compared to the direct force head version. However, the conservative RAL had nearly twice the relative force MAE gap to the baseline, while being within threshold for the energy MAE on the OMol25 dataset. A likely cause is that the conservative force differentiates the routing weights in BandMoE, which adds a force term inside each transition window that a direct force head never sees. 
Reflection symmetry restriction alone had a minor but steady improvement on the force MAE on both datasets and on energy on OMol25, OMat24 energy is within noise (Table \ref{tab:o3}); the improvement was more pronounced in low-data regimes, consistent with the added symmetry bias (Table~\ref{tab:o3}). Together, these results suggest that less angular resolution is needed at longer interatomic distances, consistent with the faster decay of higher-degree terms in the electrostatic multipole expansion. While RAL introduces a measurable MAE increase, it improves inference speed significantly while remaining fully equivariant.

Table \ref{tab:l_ablation} shows the effect of increasing $\Lmax = 4..8$ and compares the speedup and energy and force accuracies on the same number of steps. As expected, RAL with $\Lmax=4$ has a higher F/E MAE compared to the dense baseline. Increasing $\Lmax$ gradually decreases the E/F MAE while simultaneously decreasing the forward speedup. However, RAL at $\Lmax=6$ represents a sweet-spot: it has similar speed as the dense baseline but has $2.83\%$ and $0.8\%$ lower MAEs for F/E, respectively. These results highlight, that with the same number training steps, RAL can reach better accuracy than their dense counterpart while preserving the same forward speedup. Further increasing $\Lmax$ widens the gap between the dense baseline and the RAL models. For example, the $\Lmax=8$ RAL model is roughly half the speed of the dense baseline, with $4.68\%$ lower force MAE, while the corresponding dense model at $\Lmax=8$ reached $9.57\%$ lower force MAE while being four times slower than the baseline. The dense counterparts for all the RAL models are in the Appendix Table \ref{tab:full_dense_table}.

\begin{table}
\centering
\tiny
\caption{$\Lmax$ ablation of RAL against the dense baseline on the $4M$ OMol25 subset trained for $400k$ steps. All models use $\mathrm{O}(3)$ setting on a direct training. $\Delta$ and forward speedup are relative to the dense baseline model. Force MAE in meV/\Ang, energy MAE in meV/atom, throughput in atoms/s trained and evaluated on GH200.
}
\resizebox{\textwidth}{!}{%
\begin{tabular}{llclcrrrrrrrr}
\toprule
model & $\Lmax$ & throughput & fw. speedup & $F$ MAE & $\Delta F$ (\%) & $E$ MAE & $\Delta E (\%)$ \\
\midrule

dense baseline & 4 & 30.1k & -- & 10.056 & -- & 1.722 & -- \\
\hdashline
RAL+BandMoE & 4 & 48.5k & $1.61\times$ & 10.431 & $+3.73$ & 1.768 & $+2.65$ \\
RAL+BandMoE & 5 & 36.1k & $1.20\times$ & 10.043 & $-0.13$ & 1.742 & $+1.17$ \\
\hl{RAL+BandMoE} & \hl{6} & \hl{28.3k} & \hl{$0.94\times$} & \hl{9.771} & \hl{$-2.83$} & \hl{1.709} & \hl{$-0.80$} \\

RAL+BandMoE & 7 & 22.4k & $0.74\times$ & 9.630 & $-4.24$ & 1.667 & $-3.19$ \\
RAL+BandMoE & 8 & 15.9k & $0.53\times$ & 9.585 & $-4.68$ & 1.704 & $-1.09$ \\
\hdashline
dense & 8 & 6.9k & $0.23\times$ & 9.094 & $-9.57$ & 1.611 & $-6.45$ \\

\bottomrule
\end{tabular}%
}
\label{tab:l_ablation}
\end{table}

Increasing the gate penalty strengthens angular truncation, improving throughput at the cost of force accuracy (Appendix~\ref{app:ablations_lambda}). Fixed band boundaries perform within the measured noise of learned boundaries, whereas uniformly reducing $\Lmax$ to $3$ substantially degrades accuracy (Appendix~\ref{app:angular_allocation}).

\begin{figure}[ht]
    \centering
    \includegraphics[width=1\linewidth]{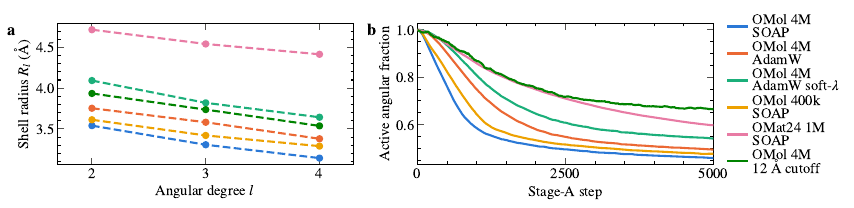}
    \caption{Angular truncation learned during Stage A, for six runs differing in dataset, scale, optimizer and cutoff. \textbf{(a)} Average shell radius $R_\ell$ in \Ang\ at the end of Stage A against angular degree $\ell$. \textbf{(b)} Active angular fraction against Stage-A step. The plotted quantity is the averaged gate value $g_\ell(r_e)$, normalized by its own value at step $0$. The AdamW $4M$ OMol25 run was trained for $40k$ steps, $400k$ subset for $30k$ steps, SOAP for $85k$. The run on the $1$M OMat24 training split used $60$k steps. The radii are frozen at step $5000$ in every run.}
    \label{fig:radii_curve}
\end{figure}

Because Stage A1 optimizes the weights and gate radii jointly, we tracked how the radii evolve across six runs that differ in cutoff, optimizer, and dataset size (Figure~\ref{fig:radii_curve}). All radii start at the $6.0\,\Ang$ cutoff. The active angular fraction drops quickly and has completed most of its decline by step $5000$ in every run (Figure~\ref{fig:radii_curve}b). In all runs the learned radii decrease with degree (Figure~\ref{fig:radii_curve}a): after Stage A1 on $400$k structures without a floor, they are $[6.2, 3.47, 3.28, 3.03]\,\Ang$ on OMol25 and $[6.15, 4.00, 3.76, 3.64]\,\Ang$ on OMat24, with the dipole radius rising above the cutoff. This ordering agrees with the $r^{-(\ell+1)}$ decay of Equation~\eqref{eq:potential}. Because $R_1$ lies close to the cutoff, the final configuration fixes the dipole gate radius at $\max(R_1, 6.5\,\Ang)$. Varying the stage durations and learning-rate schedules gave no significant improvement (Appendix~\ref{app:ablations_phaseshare}).

On a sample of $500$ molecules from the  OMol25 dataset comprising $1.81$M edges, the gate radii kept the degree-$1$ active on every edge and degrees $2$, $3$, and $4$ active on $38\%$, $34\%$, and $31\%$ of the edges, respectively. Refer to Appendix~\ref{app:radii} for the per-degree and per-block values and the gate plots (Figure~\ref{fig:radii_panels}).

To test whether RAL and Band-MoE transfer beyond the eSCN family, we applied them to NequIP \citep{batzner2022nequip} and EquFlashV2 \citep{lee2025flashtp}. For NequIP-L ($\Lmax=3$), we trained the dense baseline and RAL using direct force head and the recipe from the official code, with a constant learning rate for $60k$ steps. For NequIP-XL, we compared dense and RAL under cosine scheduler for $120k$ steps, doubling the budget. For EquFlashV2, we followed the official training recipe and used the custom kernels from the official code. All models were trained on the OMat24 1M training split and evaluated on the official 100k validation split on a $4\times$ NVIDIA H100 GPUs, speed was measured on a single H200, matching our earlier setup. Further configuration details can be found in Appendix~\ref{app:transfer}.

\begin{table}[ht]
\centering
\tiny 
\caption{RAL approach transferability study on $1M$ OMat24 dataset. $E$ MAE is in meV/atom, $F$ MAE is in meV/\Ang. $\Delta$ is relative to the dense baseline. NequIP models' inference speed were evaluated at $16k$ atoms batch size. EquFlashV2 models were evaluated at $12k$ atoms which maximum batchsize for dense model.}
\resizebox{\linewidth}{!}{%
\begin{tabular}{lrrrrrrr}
\toprule
model & $\Lmax$ & throughput & fw. speedup & $F$ MAE & $\Delta F$ (\%) & $E$ MAE & $\Delta E$ (\%) \\
\midrule
NequIP-L dense & 3 & 110.4k & -- & 98.936 & -- & 23.547 & -- \\
NequIP-L RAL & 3 & 164.3 & 1.49$\times$ & 99.403 & +0.47 & 23.748 & +0.85 \\

NequIP-XL dense & 4 & 22.8k & -- & 93.320 & -- & 20.544 & -- \\
NequIP-XL RAL & 4 & 48.2 & 2.12$\times$ & 95.406 & +2.23 & 21.188 & +3.14 \\

EquFlashV2 dense & 4 & 15.0k & -- & 70.32 & -- & 15.97 & -- \\
EquFlashV2 RAL & 4 & 23.1k & 1.54x & 72.35 & +2.9 & 16.58 & +3.84 \\

\bottomrule
\end{tabular}%
}
\label{tab:transferability}
\end{table}

Table~\ref{tab:transferability} shows that RAL transfers to both architectures. RAL increased the throughput of NequIP-L by $1.49\times$ at $+0.47\%$ force MAE, and that of the larger NequIP-XL by $2.12\times$ at $+2.23\%$. On EquFlashV2, which uses a conservative force head, RAL achieved a $1.54\times$ speedup at $+2.9\%$ force MAE. Peak memory usage decreased from $21.15$ to $14.52$ GB ($31.3\%$) for NequIP-L, from $54.31$ to $32.58$ GB ($40.0\%$) for NequIP-XL, and from $108.4$ to $59.0$ GB ($45.6\%$) for EquFlashV2. These results demonstrate consistent computational and memory savings across distinct equivariant architectures, with modest accuracy trade-offs.

\begin{figure}[h]
    \centering
    \includegraphics[width=1.0\linewidth]{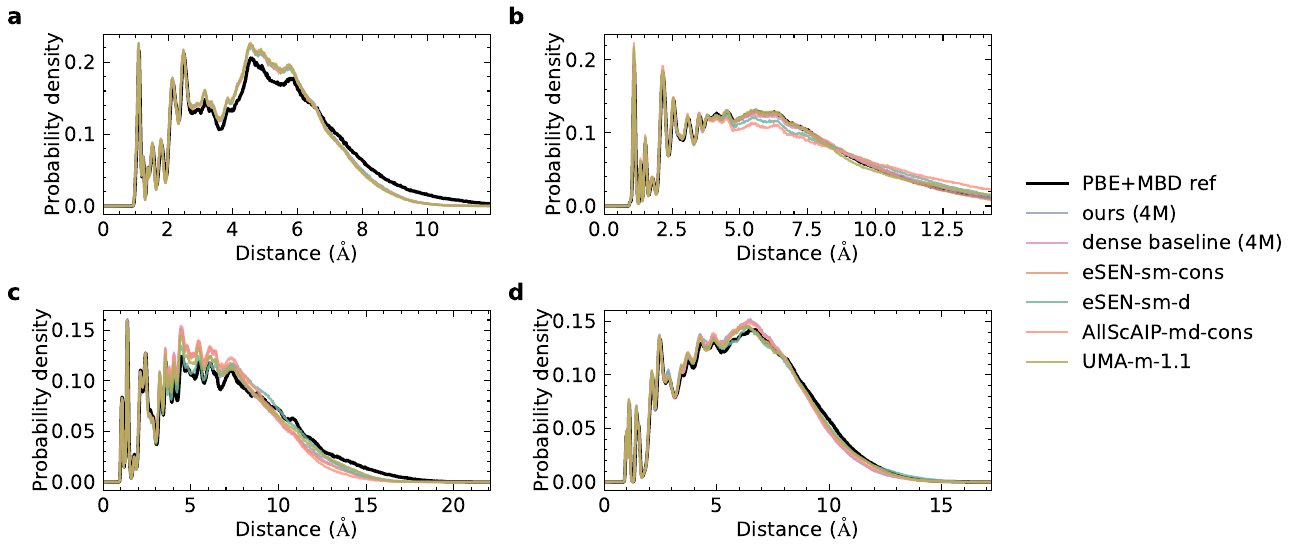}
    \caption{Interatomic distance distributions from zero-shot MD with six MLIPs against the MD22 reference trajectories. \textbf{a} Ac-Ala3-NHMe. \textbf{b} DHA. \textbf{c} AT-AT. \textbf{d} Stachyose. The remaining MD22 systems are shown in Appendix~\ref{app:mol_dynamics}.}
    \label{fig:md22_results}
\end{figure}

We performed zero-shot molecular dynamics simulation on the MD22 dataset's seven molecules (Figures \ref{fig:md22_results} and \ref{fig:app_md22}). Figure \ref{fig:md22_results}a--d shows the interatomic distance distributions from molecular dynamics simulations of four MD22 molecules using six models and the reference distributions (with the only exception of buckyball-catcher (Figure~\ref{fig:app_md22}b)). We must highlight that our model was only trained on $4M$ OMol25 datapoints, while the other models were trained on all $102$M OMol25 datapoints. RAL produces distributions similar to those of the matched dense baseline, suggesting that angular truncation preserves structural sampling under the tested conditions. Its distributions are also comparable to those obtained with larger models, such as AllScAIP-md-cons and UMA-m-1.1.

\begin{figure}
    \centering
    \includegraphics[width=1.0\linewidth]{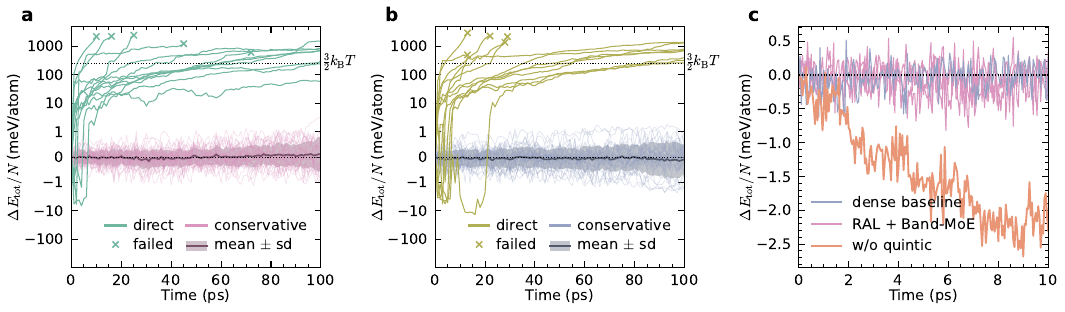}
    \caption{Energy conservation in NVE molecular dynamics at 2000K.
    \textbf{a, b} Change of the total energy per atom over 100 ps for 13 molecules, seven from MD22 and six from the OMol25 validation set, with RAL + Band-MoE (\textbf{a}) and the dense baseline (\textbf{b}). Thin lines are single trajectories: direct-- (one seed) and conservative force head (three seeds) per model. The dark line and shaded band are the mean and $\pm 1$ standard deviation over the 39 conservative trajectories. Crosses mark failed trajectories.
    \textbf{c} Total-energy change over 10 ps for DHA with the conservative models: dense baseline, RAL + Band-MoE, and the same RAL + Band-MoE model without the quintic smoothstep (w/o quintic).
    }
    \label{fig:nve_conser}
\end{figure}

Figure~\ref{fig:nve_conser} shows NVE MD simulations at $2000$\,K of the seven MD22 molecules and six OMol25 validation molecules (Figure~\ref{fig:omol_molecules}a--b) with the dense baseline and RAL for both the conservative and direct force heads. The conservative models were trained on the 4M OMol25 subset, while the direct-force head was trained on the full 102M OMol25 training set. With the conservative force head, none of the $78$ trajectories failed during the $100$\,ps simulation. The largest energy drift was $0.018$\,meV/atom/ps for the dense baseline and $0.014$\,meV/atom/ps for RAL (Figure~\ref{fig:nve_conser}a). Furthermore, both the dense and the RAL conservative trajectories showed similar mean and standard deviations and different seeds did not have a major effect on the conservative experiments. Out of $13$ the direct force head trajectories $5$ failed for both the dense baseline and RAL. The failure of the direct force head was expected and reported previously \citep{fu2025esen,bigi2025darkside}. The standard deviation of the energy of a conservative model needs to follow the $dt^2$ scaling in a stable MD simulation with the used velocity-Verlet integrator \citep{Hairer_Lubich_Wanner_2003}. Figure~\ref{fig:nve_dt} shows on an $\lambda^5$-phosphorane (\textbf{1}) and Ac-Ala3-NHMe that the RAL models have the same standard deviation and follow the same $dt^2$ scaling as the dense baselines. If the quintic smoothstep between the degree bands is turned off, the RAL model degraded energy over time the on DHA molecule compared to the RAL or the dense baseline (Figure~\ref{fig:nve_conser}c). Overall, these results shows that our conservative RAL+BandMoE and direct models behave the same as their dense counterparts. More importantly, the conservative models are consistent in the MD simulations even up to $2000$K for several different molecules from both in-domain and zero-shot testing cases.

\section{Discussion}
\label{sec:discussion}

Our results suggest that allocating different angular resolutions to edges can be considered alongside other model parameters, such as depth or channel count. RAL retains higher-degree features on shorter edges and reduces computational cost. These learned radii therefore describe the retained angular resolution under the training objective, rather than being physical interaction ranges. Our trained RAL models also have significantly higher inference throughput compared to similarly sized UMA models while having comparable energy and force accuracy. With a higher computational budget, training RAL on deeper and wider models would allow us to further push the speed--accuracy Pareto front of MLIPs. We showed that enforcing reflection symmetry on the eSCN-style edge-convolutions simplifies learning energy predictions for mirror-image configurations from data. The larger accuracy improvements in the low-data regime support this interpretation. The reflection-symmetry restriction can be used independently of RAL. We performed extensive NVE and NVT experimentations on the MD22 and OMol25 datasets molecules and showed that both the direct conservative RAL+BandMoE shows similar trajectories as their dense counterparts.

Therefore, the practical use of RAL depends on the intended application. For example, in large-scale molecular simulations, where current MLIPs are still too expensive or memory-limited, RAL can offer up to $2\times$ speedup with only a minor accuracy loss. Furthermore, RAL is architecture-agnostic and could be applied to other MLIPs as a general approach.

\section*{Acknowledgments}

The research reported in this publication was supported by the Center of Excellence for Generative AI at King Abdullah
University of Science and Technology (KAUST). The authors acknowledge the computational resources provided by Ibex, Orix, and Shaheen III GPU partition, managed by the Supercomputing Core Laboratory at KAUST.

\section{Conclusion}
\label{sec:conclusion}
In this work, we introduced RAL and Band-MoE, which adapt angular resolution to edge length and reduce edgewise computation in equivariant MLIPs. RAL scores higher in terms of speed and accuracy than models of similar size. Furthermore, we showed that with the same training setup, RAL with higher $\Lmax$ can reach lower E/F MAE while having similar inference throughput. We also showed that replacing the symmetry operations in the $\mathrm{SO}(2)$ to an $\mathrm{SO}(2)$ edge convolution reduces the model's parameter count by $25.9\%$ while slightly improving speed and energy and force prediction accuracy. We found that the gate radii averaged over blocks decreased with degree on OMol25 and OMat24 under degree-increasing penalty weights. We showed that the penalty weights set the speed--accuracy trade-off. On the $4$M OMol25 training split, RAL reached $2.10\times$ the batched inference throughput of the dense baseline at $2.21\%$ higher force MAE, and on the $102$M split it reached $1.64\times$ at $3.44\%$ compared to the dense baseline. These findings support allocating angular resolution according to distance as an approach to reducing MLIP evaluation cost.
\label{sec:maintext_end}

\subsection*{AI use statement}
Generative AI tools assisted with editing, restructuring, and formatting of this manuscript. Generative AI tools were used to implement code snippets, scripts; and to help with general coding and debugging during development. Generative AI tools were not used to generate ideas, create figures, plan the research, design experiments, evaluate the results. The authors are responsible for the final text, claims, and all supporting artifacts.

\subsection*{Ethics statement}
This work uses published molecular and materials datasets to study interatomic potentials. It involves no human subjects, no personal data, and no dual-use concern beyond computational chemistry in general.

\subsection*{Reproducibility statement}
Section~\ref{sec:setup} describes the experimental setup; Appendices~\ref{app:hparams}, \ref{app:proofs}, and \ref{app:cost} provide training settings, proofs and gate-support conditions, and the cost model and speed predictor, respectively.

\clearpage
\bibliographystyle{iclr2027_conference}
\bibliography{refs}

\appendix
\newpage

\section{Results for $400$k OMol25 subset}
\label{app:full_results}

Table~\ref{tab:main_full} lists the penalty weights, energy and force MAE, and speedups of the six $400$k runs that Section~\ref{sec:setup} describes.

\begin{table}[h]
\centering
\small
\caption{Six $400$k runs, $30$k steps each, $4\times$H200, no activation checkpointing, one run per row. All six use the $\mathrm{SO}(3)$ backbone, and the RAL rows execute the degree-$k$ operators through per-edge bucketing (not Band-MoE); $\lambda_1 = 0$ with the radius floor $r^{\text{floor}}_1 = 6.5\,\Ang$. $\Delta E$ and $\Delta F$ are relative to the dense baseline of the same domain. Inference measurement: forward is one forward pass; gradient-serving is one forward and one backward pass. $F$ MAE is in (meV/\Ang) and $E$ MAE is in (meV/atom). Accuracy was measured on $10k$ slice of official validation sets for both domains. Fw and bckw denote forward and backward respectively.}
\label{tab:main_full}
\setlength{\tabcolsep}{3pt}
\begin{tabular}{llrrrrrrr}
\toprule
domain & model & $\lambda_{2,3,4}$ & $E$ MAE & $\Delta E$ (\%) & $F$ MAE & $\Delta F$ (\%) & forward & fw + bckw \\
\midrule
\multirow{3}{*}{OMat24}
 & dense baseline & -- & 16.667 & -- & 93.062 & -- & $1.00\times$ & $1.00\times$ \\
 & RAL  & 0.5, 0.7, 0.9 & 16.652 & $-0.09$ & 94.695 & $+1.75$ & $1.45\times$ & $1.36\times$ \\
 & RAL & 1.0, 1.4, 1.8 & 16.871 & $+1.22$ & 95.550 & $+2.67$ & $1.58\times$ & $1.49\times$ \\
\midrule
\multirow{3}{*}{OMol25}
 & dense baseline & -- & 3.026 & -- & 16.494 & -- & $1.00\times$ & $1.00\times$ \\
 & RAL & 0.5, 0.7, 0.9 & 2.870 & $-5.16$ & 17.030 & $+3.25$ & $1.43\times$ & $1.42\times$ \\
 & RAL & 1.0, 1.4, 1.8 & 3.035 & $+0.30$ & 17.147 & $+3.96$ & $1.52\times$ & $1.50\times$ \\
\bottomrule
\end{tabular}
\end{table}

\section{Computational cost and speedup}
\label{app:cost}

At maximum retained degree $k$, the $\mathrm{SO}(2)$ mixing work of an edge is $\sum_{m=0}^{k}(k-m+1)^2C^2 \approx \tfrac{1}{3}(k+1)^3C^2$, because the order-$m$ block acts on $k-m+1$ degrees, while the two Wigner rotations cost $(k+1)^4C$. The ratio of the two terms is $C/(3(k+1))$, which is $8.5$ at $C = 128$ and $k = 4$, so the mixing term gives Equation~\eqref{eq:cost}. Under this cube model, reducing an edge from $k = 4$ to $k = 2$ lowers its cost $4.63\times$, while the coefficient count ($25 \to 9$) would suggest $2.78\times$.

\subsection{Runtime breakdown and gating overhead}

We estimated the share of runtime spent on edgewise computation by setting the edgewise output of every block to zero. The estimation attributed $88\%$ of the training-step time at $4000$ atoms and $89.5\%$ of the forward-pass time at $6500$ atoms to edgewise computation. Both measurements used the $\mathrm{SO}(3)$ backbone in BF16 with activation checkpointing disabled. Each batch contained one non-periodic system of uniformly random atoms in a cube at a number density of $0.033\,\Ang^{-3}$, with a $6\,\Ang$ cutoff. Profiling the same script and batch attributed $87.4$--$87.8\%$ of the forward-pass time to edgewise computation, providing a cross-check of the ablation.

The synthetic geometry had $26.4$ edges per atom, compared with $35.5$--$36.0$ in OMol25 validation batches. With an edgewise share of $0.895$, retaining a fraction $s$ of the edgewise cost bounds the total speedup by $1/(0.895\,s+0.105)$, assuming the remaining cost is unchanged. At $s=0.4$, this bound is approximately $2.2\times$.

The masked computation evaluates the full expansion before applying the gates. Gating increased the forward-pass time relative to the dense baseline by $9$--$11\%$ for batches of $1000$--$6500$ atoms and by $6\%$ for smaller batches. The degree-$k$ operators incorporate two of the four gate multiplications into the Wigner matrices using $\operatorname{diag}(g)(Dx)=(\operatorname{diag}(g)D)x$. This change is bit-exact and recovers $3.7\%$ of the forward-pass time, leaving approximately $7\%$ overhead. The degree-$k$ operators must therefore run more than $1.07\times$ faster than the dense computation to offset this overhead.

\subsection{Retained computation and speedup prediction}
\label{app:shard}

We estimate the fraction of angular computation retained by a checkpoint from its gate radii and a sample of edge lengths. Relative to evaluating every edge at $\Lmax$, this fraction is:
\begin{equation}
\Shard \;=\; \mathbb{E}_{e}\!\left[\frac{(k_e+1)^3}{(\Lmax+1)^3}\right],
\label{eq:shard}
\end{equation}
where $k_e$ denotes the maximum retained degree of edge $e$, the largest $k$ with $r_e < R_\ell$ for every $\ell \le k$ (equivalently $g_\ell(r_e) > 0$ for every $\ell \le k$; $g_0 \equiv 1$). $\Shard$ needs no forward pass and no additional training, and at fixed radii it does not depend on the transition widths. The mean-gate penalty in Equation~\eqref{eq:sparsity} does not directly measure the computation skipped. Narrowing the degree-1 transition increased the summed mean gate value $S=\sum_\ell\mathbb{E}_e[g_\ell]$ from $1.21$ to $1.37$ without changing the measured speed. Moreover, the same value of $S=1.375$ in the two domains corresponded to speeds differing by $1.5\times$.

The reduction applies only to edgewise computation, and the degree-$k$ operators introduce gather, scatter, and concatenation costs. We account for the unchanged computation using an Amdahl model \citep{amdahl1967} and fit one factor to the fraction of the predicted gain realized:
\begin{equation}
\text{speedup} \;=\; 1 \;+\; \rho \left(\frac{1}{f\,\Shard + (1-f)} - 1\right),
\qquad f = 0.895 ,
\label{eq:predictor}
\end{equation}
where $\rho$ denotes the realized fraction of the predicted speedup above one and $f$ the edgewise share of a forward pass at $6500$ atoms. The model estimates speed after the radii have been learned; it does not estimate accuracy. Table~\ref{tab:predictor} lists $\Shard$, the two ceilings, and $\rho$ for the four RAL runs of Table~\ref{tab:main_full}.

\begin{table}[t]
\centering
\small
\caption{Fraction of angular computation retained and realized fraction for the four RAL runs of Table~\ref{tab:main_full}. $\Shard$ is computed from the checkpoint radii and validation edge lengths without a forward pass. The end-to-end ceiling is Equation~\eqref{eq:predictor} at $\rho = 1$; $\rho$ is calculated from the measured forward speedup of Table~\ref{tab:main_full}. Edgewise ceiling and end-to-end ceiling refer to the upper bound on edgewise speedup and upper bound on total speedup, respectively.}
\label{tab:predictor}
\begin{tabular}{llrrrr}
\toprule
domain & $\lambda_{2,3,4}$ & $\Shard$ & edgewise ceiling $1/\Shard$ & end-to-end ceiling & $\rho$ \\
\midrule
OMat24 & 0.5, 0.7, 0.9 & 0.395 & $2.53\times$ & $2.18\times$ & 0.381 \\
OMat24 & 1.0, 1.4, 1.8 & 0.319 & $3.13\times$ & $2.56\times$ & 0.372 \\
OMol25 & 0.5, 0.7, 0.9 & 0.410 & $2.44\times$ & $2.12\times$ & 0.384 \\
OMol25 & 1.0, 1.4, 1.8 & 0.359 & $2.79\times$ & $2.35\times$ & 0.386 \\
\bottomrule
\end{tabular}
\end{table}

\subsection{Speedup model calibration}
\label{app:ablations_rho}

Across the two domains and a $1.3\times$ range of $\Shard$, $\rho$ varied by $4\%$ (Table~\ref{tab:predictor}). The pooled value $\rho = 0.379$ reproduced all four measured forward speedups within $1.0\%$, and $\rho$ calibrated on one run predicted the other three within $0.8\%$ (calibration on OMat24, $\lambda_{2,3,4} = 0.5, 0.7, 0.9$) to $1.7\%$ (calibration on OMat24, $\lambda_{2,3,4} = 1.0, 1.4, 1.8$). The functional form matters: calibrated on one run and evaluated on another, $\text{speedup} \propto 1/\Shard$ erred by $-23\%$, the model without the Amdahl term by $-1.1\%$, and Equation~\eqref{eq:predictor} by $+0.1\%$. Given a checkpoint, the estimate takes seconds on a CPU. These four runs are the $\mathrm{SO}(3)$ runs of Table~\ref{tab:main_full}, which execute the degree-$k$ operators without Band-MoE; for the Band-MoE path, $\rho$ back-solved on three Band-MoE runs on measured OMol25 geometry was $0.40$ to $0.44$ (mean $0.425$), so $\rho$ must be refit for each execution path.

\section{Speed--accuracy tradeoff}
\label{app:frontier}

Per $1\%$ of force MAE increase, the forward speedup above one in Table~\ref{tab:main_full} was $0.26$ and $0.22$ on OMat24 and $0.13$ at both penalty settings on OMol25, so OMat24 gave $1.7$ to $2.0$ times more speedup per unit of force MAE than OMol25. Neither run of either domain reached the force MAE of its dense baseline. A linear fit of the force MAE increase against $\Shard$ through the two points of each domain, propagated through Equation~\eqref{eq:predictor}, extrapolates to a speedup of $1.2$ to $1.3\times$ (OMat24) and $1.15$ to $1.2\times$ (OMol25) at zero force MAE increase. This extrapolation lies outside the measured range and rests on two points per domain.

\section{Reflection symmetry and combined results}
\label{app:combined}

Table~\ref{tab:o3} compares the dense baseline with the dense $\mathrm{O}(3)$ model, which differs from it only in the reflection-symmetric restriction (Section~\ref{sec:method1}), in five pairs of runs, and lists three capacity controls at OMol25 $40$k.

\begin{table}[t]
\centering
\small
\caption{Effect of the reflection-symmetric restriction: \textbf{(a)} compares the dense $\mathrm{O}(3)$ model with the corresponding dense baseline; each pair shares all training settings except the restriction, and each entry is a single run. $\Delta E$ and $\Delta F$ are relative to the dense baseline. \textbf{(b)} tests whether the gain can be explained by reduced parameter count alone. The phase-locked control uses $W_1=\cos(\pi/4)\,W$ and $W_2=\sin(\pi/4)\,W$. }
\label{tab:o3}
\setlength{\tabcolsep}{4pt}

\begin{subtable}{\textwidth}
\centering
\caption{Dense $\mathrm{O}(3)$ restriction across datasets, training scales, and force heads.}
\label{tab:o3-main}
\resizebox{\linewidth}{!}{%
\begin{tabular}{llrrrrrrr}
\toprule
& & & \multicolumn{3}{c}{$E$ MAE (meV/atom)}
& \multicolumn{3}{c}{$F$ MAE (meV/\Ang)} \\
\cmidrule(lr){4-6}\cmidrule(lr){7-9}
domain
& \makecell{force\\head}
& steps
& \makecell{dense\\baseline}
& dense $\mathrm{O}(3)$
& $\Delta E$ (\%)
& \makecell{dense\\baseline}
& dense $\mathrm{O}(3)$
& $\Delta F$ (\%) \\
\midrule
OMol25 $40$k & direct & $30$k
& 8.043 & 7.607 & $-5.4$
& 32.74 & 29.40 & $-10.2$ \\

OMol25 $40$k & cons. & $40$k
& 6.440 & 6.084 & $-5.5$
& 26.58 & 24.65 & $-7.3$ \\

OMol25 $4$M & direct & $240$k
& 1.393 & 1.340 & $-3.8$
& 8.72 & 8.63 & $-1.0$ \\

OMat24 $1$M & direct & $60$k
& 13.18 & 13.28 & $+0.7$
& 69.00 & 66.58 & $-3.5$ \\

OMat24 $1$M & cons. & $60$k
& 12.50 & 12.39 & $-0.9$
& 62.98 & 62.06 & $-1.5$ \\
\bottomrule
\end{tabular}%
}
\end{subtable}

\vspace{6pt}

\begin{subtable}{\textwidth}
\centering
\caption{Capacity controls on OMol25 $40$k with a direct force head and $30$k training steps.}
\label{tab:o3-controls}
\resizebox{\linewidth}{!}{%
\begin{tabular}{lrrr}
\toprule
capacity control
& $E$ MAE (meV/atom)
& $F$ MAE (meV/\Ang)
& parameters \\
\midrule
$\mathrm{SO}(3)$, $C=128$ (dense baseline)
& 8.043 & 32.74 & 22.78M \\

$\mathrm{SO}(3)$, $C=110$ (width-matched)
& 8.088 & 33.23 & 16.89M \\

$\mathrm{SO}(3)$, phase-locked
& 8.548 & 34.99 & 16.88M \\

$\mathrm{O}(3)$, reflection-symmetric restriction
& 7.607 & 29.40 & 16.88M \\
\bottomrule
\end{tabular}%
}
\end{subtable}
\end{table}
The restriction alone lowered the force MAE by $1.0$ to $10.2\%$ in the five comparisons and the energy MAE in four of the five (Table~\ref{tab:o3}); the width-matched and phase-locked $\mathrm{SO}(3)$ controls did not reproduce the decrease, so the parameter count does not explain it. Combining RAL, Band-MoE, the restriction, and the SOAP optimizer gave $25.9\%$ fewer parameters, $50\%$ lower training memory, $38\%$ higher Stage B training throughput, $25.4\%$ lower force MAE, and $38.4\%$ lower energy MAE than the dense baseline trained with AdamW (direct force head, $6500$ atoms per GPU batch). Most of this accuracy change comes from the optimizer, because SOAP alone lowered the force MAE of the dense $400$k model by $25.6\%$ (Appendix~\ref{app:optim}).

\section{Ablations}
\label{app:ablations}
\subsection{Effect of $\Lmax$ on dense and RAL}
\label{sec:lmax_ablation}

Table~\ref{tab:full_dense_table} reports the full $\Lmax$ sweep for RAL and for the corresponding dense models. The forward speedup of RAL over the dense model of the same $\Lmax$ grows with $\Lmax$, from $1.05\times$ at $\Lmax=2$ to $2.32\times$ at $\Lmax=8$, because the higher degrees dominate the edgewise cost (Eq.~\ref{eq:cost}) and RAL removes them on the long edges. The force MAE of RAL is $1.5\%$ above that of the dense model at $\Lmax=2$ and $3.0$--$4.5\%$ above it for $\Lmax\ge4$, which exceeds the single-run noise threshold of $\approx 2.5\%$ (Appendix~\ref{app:energy_noise}). The energy MAE gap is not monotone in $\Lmax$ ($+1.2\%$ to $+4.5\%$ for $\Lmax\ge4$) and is below the noise threshold of $6$--$8\%$ in all rows. Both dense and RAL models improve with $\Lmax$, so a higher $\Lmax$ combined with RAL can reach a given accuracy at lower cost than the dense model at a smaller $\Lmax$ (Table~\ref{tab:l_ablation}).

\begin{table}[ht]
\centering
\caption{$\Lmax$ ablation of RAL against dense models on the $4M$ OMol25 subset trained for $400k$ steps. All models use $\mathrm{O}(3)$ setting on a direct training. $\Delta$ is relative to the dense model in the same pair. Forward speedup is relative to the dense model.
}
\resizebox{\textwidth}{!}{%
\begin{tabular}{llclcrrrrrrrr}
\toprule
model & $\Lmax$ & throughput & fw. speedup & $F$ MAE & $\Delta F$ (\%) & $E$ MAE & $\Delta E (\%)$ \\
\midrule

dense baseline & 2 & 70.0k & -- & 13.078 & -- & 2.015 & -- \\
RAL & 2 & 73.5k & $1.05\times$ & 13.274 & $+1.50$ & 2.056 & $+2.05$ \\
\hdashline
dense baseline & 4 & 30.1k & -- & 10.056 & -- & 1.722 & -- \\
RAL & 4 & 48.5k & $1.61\times$ & 10.431 & $+3.73$ & 1.768 & $+2.65$ \\
\hdashline
dense baseline & 5 & 20.1k & -- & 9.705 & -- & 1.685 & -- \\
RAL & 5 & 36.1k & $1.79\times$ & 10.043 & $+3.48$ & 1.742 & $+3.38$ \\
\hdashline
dense baseline & 6 & 14.0k & -- & 9.427 & -- & 1.652 & -- \\
RAL & 6 & 28.3k & $2.01\times$ & 9.771 & $+3.65$ & 1.709 & $+3.41$ \\
\hdashline
dense baseline & 7 & 11.1k & -- & 9.242 & -- & 1.668 & -- \\
RAL & 7 & 22.4k & $2.01\times$ & 9.630 & $+4.20$ & 1.667 & $-0.06$ \\
\hdashline
dense baseline & 8 & 6.9k & -- & 9.094 & -- & 1.611 & -- \\
RAL & 8 & 15.9k & $2.32\times$ & 9.585 & $+5.40$ & 1.704 & $+5.73$ \\

\bottomrule
\end{tabular}%
}
\label{tab:full_dense_table}
\end{table}

\subsection{Dipole penalty}
\label{app:ablations_dipole_lambda}

An initial penalty proportional to the coefficient count, $\lambda_\ell = \lambda\,(2\ell+1)$, moved $R_1$ below the graph cutoff, although degree $1$ costs $8$ of the $125$ units of the full expansion under Equation~\eqref{eq:cost}. Table~\ref{tab:dipole} pairs runs with identical $\lambda_{2,3,4}$ that differ only in $\lambda_1$. Lowering $\lambda_1$ to $0.001$ left $R_{2,3,4}$ unchanged and reduced the force MAE increase from $+5.6\%$ to $+1.9\%$ and from $+10.0\%$ to $+3.0\%$, so $\lambda_1$ controls $R_1$ and $\lambda_{2,3,4}$ control $R_{2,3,4}$. The runs with the larger $\lambda_1$ were faster because an edge beyond $R_1$ keeps only degree $0$, that is, $1$ spherical-harmonic coefficient instead of the $4$ of degrees $0$ and $1$; this speedup cost $3.7$ and $7.0$ percentage points of force MAE. The final configuration therefore sets the radius floor $r^{\text{floor}}_1 = 6.5\,\Ang$, which keeps the dipole gate at one on every edge within the cutoff.

\begin{table}[h]
\centering
\small
\caption{Dipole penalty ablation on OMol25 $400$k, one run per row. Each pair shares $\lambda_{2,3,4}$ and differs only in $\lambda_1$; $R_{2,3,4}$ differ by at most $0.53\%$ within a pair.}
\label{tab:dipole}
\resizebox{\linewidth}{!}{%
\begin{tabular}{llrrrr}
\toprule
$\lambda_1$ & $\lambda_{2,3,4}$ & $R_1$ (\Ang) & $R_{2,3,4}$ (\Ang) & $\Delta F$ vs. dense baseline (\%) & relative speed \\
\midrule
$0.15$  & 0.25, 0.35, 0.45 & 5.60 & 4.23, 4.01, 3.79 & $+5.6$ & $1.40\times$ \\
$0.001$ & 0.25, 0.35, 0.45 & 6.43 & 4.24, 4.00, 3.80 & $+1.9$ & $1.36\times$ \\
\midrule
$0.45$  & 0.75, 1.05, 1.35 & 4.97 & 3.74, 3.55, 3.36 & $+10.0$ & $1.60\times$ \\
$0.001$ & 0.75, 1.05, 1.35 & 6.46 & 3.76, 3.56, 3.37 & $+3.0$ & $1.49\times$ \\
\bottomrule
\end{tabular}%
}
\end{table}

\subsection{$\lambda$-Penalty weights ablation}
\label{app:ablations_lambda}

The weights $\lambda_{2,3,4}$ set how strongly Stage A1 shrinks the gate radii $R_2, R_3, R_4$, and hence the trade-off between speed and accuracy. Table~\ref{tab:lambda_frontier} compares two settings on OMol25 $4$M, with speedups measured relative to the dense $\mathrm{O}(3)$ model. Doubling all weights from $(0.25, 0.35, 0.45)$ to $(0.5, 0.7, 0.9)$ moves the band boundaries $(R_2, R_3)$ from $(4.09, 3.82)\Ang$ to $(3.75, 3.58)\Ang$, raises the forward speedup from $1.39\times$ to $1.45\times$, and increases the force MAE relative to the dense model from $+0.01\%$ to $+0.80\%$. Both differences in force MAE are below the single-run noise threshold of $\approx 2.5\%$ (Appendix~\ref{app:energy_noise}), so this experiment resolves the effect of $\lambda$ on speed and on the band boundaries, but not on accuracy. The larger-scale sweep on $400$k structures (Table~\ref{tab:main_full}, both OMol25 and OMat24) shows the same monotone trend, with larger $\lambda$ giving higher speedup and larger force error. The speedup gained per unit of $\lambda$ is small in this range, and the achievable speedup is bounded by the retained-computation fraction $S_{\text{hard}}$ (Appendix~\ref{app:cost}). The accuracy and speedup in Table~\ref{tab:main} differ from those in this table because Table~\ref{tab:main} uses more training steps and therefore learns different radii.

\begin{table}[ht]
\centering
\caption{Penalty weights and the resulting band boundaries, force MAE, and forward speedup (fw). OMol25 $4$M, $40$k steps with $5$k Stage A1 steps, $8\times$H100; forward speedup relative to the dense $\mathrm{O}(3)$ model. Band bound. denotes the band boundaries $R_2$ and $R_3$.}
\label{tab:lambda_frontier}
\begin{tabular}{lccrrr}
\toprule
model & $\lambda_{2,3,4}$ & band bound. (\Ang) & $F$ MAE (meV/\Ang) & $\Delta F$ (\%) & fw. speedup \\
\midrule
dense $\mathrm{O}(3)$ & -- & -- & 12.880 & -- & $1.00\times$ \\
RAL & 0.25, 0.35, 0.45 & 4.093, 3.820 & 12.881 & $+0.01$ & $1.39\times$ \\
RAL & 0.50, 0.70, 0.90 & 3.754, 3.582 & 12.983 & $+0.80$ & $1.45\times$ \\
\bottomrule
\end{tabular}
\end{table}

\subsection{Transition width}
\label{app:ablations_width}

The transition width $w_\ell$ sets which edges give $R_\ell$ a gradient, because $\partial g_\ell/\partial R_\ell \ne 0$ only for $R_\ell - w_\ell < r < R_\ell$, and it sets how strongly the active degrees are attenuated. At fixed radii, it does not change which degrees are active, because that condition is $r < R_\ell$. With $w_1 = 0.5$ and $1.0\,\Ang$, the force MAE differed by $0.02$ percentage points (two seeds), and both settings had a lower force MAE than $w_1 = 2.0\,\Ang$ at equal inference speed. For $\ell \ge 2$, $R_\ell = 3$ to $3.5\,\Ang$ and $w_\ell = 2\,\Ang$ place $R_\ell - w_\ell$ at $1$ to $1.5\,\Ang$, so the gate equals one only for the shortest edges and most active edges at these degrees are attenuated. We fixed $w_{1,2,3,4} = 0.5, 2, 2, 2\,\Ang$ throughout.

\subsection{Training-stage duration and learning-rate scheduling}
\label{app:ablations_phaseshare}

Across Stage A shares of $20$ to $50\%$ and Stage B peak learning-rate factors of $0.6$ and $0.8$, the force MAE varied by at most $1.21\%$, below the $2.6\%$ noise threshold (Table~\ref{tab:lr_schedule_ablation}; OMol25 $4$M, $200$k steps, $8\times$GH200, full validation split).

\begin{table}[h]
\centering
\small
\caption{Stage A share and learning-rate (LR) schedule ablation on OMol25 $4$M, $200$k steps, one run per row. Stage B start LR vs. single cosine compares the learning rate at the start of Stage B with that of single uninterrupted cosine schedule at the same step; LR sum is the learning rate summed over the run, relative to the same single-cosine schedule. $F$ MAE is reported in (meV/\Ang), $E$ MAE in (meV/atom). $\Delta F$ is relative to the best row.}
\label{tab:lr_schedule_ablation}
\begin{tabular}{rrrrrrr}
\toprule
\makecell{Stage A \\ share (\%)} & \makecell{Stage B peak \\ LR ($\times$ base)} & \makecell{Stage B start LR \\ vs. cosine (\%)} & \makecell{LR sum vs. \\ single cosine (\%)} & $E$ MAE & $F$ MAE & \makecell{$\Delta F$ \\ vs. best (\%)} \\
\midrule
20 & 0.6 & $-33.7$ & $-13.3$ & 1.7842 & 10.467 & $+1.21$ \\
20 & 0.8 & $-11.6$ & $+2.5$  & 1.7783 & 10.369 & $+0.26$ \\
30 & 0.6 & $-24.6$ & $-2.5$  & 1.7798 & 10.416 & $+0.72$ \\
30 & 0.8 & $+0.5$  & $+11.4$ & 1.7609 & 10.342 & $0.00$ \\
50 & 0.6 & $+18.8$ & $+11.4$ & 1.7471 & 10.388 & $+0.44$ \\
50 & 0.8 & $+58.4$ & $+21.3$ & 1.7451 & 10.352 & $+0.10$ \\
\bottomrule
\end{tabular}
\end{table}

\subsection{Angular allocation}
\label{app:angular_allocation}

To test whether the learned radii matter, we compared RAL with learned band boundaries against two fixed allocations of the band boundaries $(R_2, R_3)$ and against a uniform reduction of the angular bandwidth to $\Lmax=3$ (Table~\ref{tab:radii_ablation}). All three RAL variants use Band-MoE with expert degrees $\{1,2,4\}$ and differ only in the boundaries. The first fixed allocation, $(3.41, 3.16)\,\Ang$, is taken from a reference run, and the second, $(5.00, 2.64)\,\Ang$, is an alternative allocation. Learned radii gave the lowest force MAE of the three RAL variants, whereas the energy MAE did not favor either option. All of these differences are below the single-run noise thresholds ($\approx 2.5\%$ for force and $6$--$8\%$ for energy; Appendix~\ref{app:energy_noise}), so this ablation shows that RAL is not sensitive to the exact boundaries in this range, rather than that learned radii are strictly better. Uniformly reducing the angular bandwidth to $\Lmax=3$ was $+5.7\%$ worse in force MAE relative to learned RAL and $+8.0\%$ relative to the dense $\Lmax=4$ model, which indicates that the benefit comes from retaining the higher degrees on short edges only. The three RAL variants follow a staged schedule that differs from that of the main RAL run, and Table~\ref{tab:radii_ablation} does not report throughput, which depends on the fraction of edges assigned to each expert.

\begin{table}[t]
\centering
\caption{Angular-allocation ablations on the full OMol25 validation split after training on the $4$M split. All models use direct force prediction and the reflection-symmetric $\mathrm{O}(2)$ edge operator. Band boundaries $(R_2,R_3)$ are in \Ang. All three RAL variants use Band-MoE with maximum expert degrees $\{1,2,4\}$. Their staged training schedule differs from that of the main RAL run.}
\label{tab:radii_ablation}
\begin{tabular}{lccrr}
\toprule
Model & Band boundaries (\Ang) & $L_{\max}$ & $E$ MAE (meV/atom) & $F$ MAE (meV/\Ang) \\
\midrule
Dense baseline & -- & 4 & 1.749 & 10.276 \\
Dense, uniform  & -- & 3 & 1.7981 & 11.102 \\
\midrule
RAL, learned & learned & 4 & 1.763 & 10.503 \\
RAL, fixed & $(3.4096,3.1598)$ & 4 & 1.7551 & 10.564 \\
RAL, fixed & $(5.00,2.64)$ & 4 & 1.7420 & 10.667 \\
\bottomrule
\end{tabular}
\end{table}

\section{Optimizers}
\label{app:optim}

Table~\ref{tab:main} uses AdamW, as the UMA configuration does \citep{wood2025uma}. SOAP \citep{vyas2025soap} lowered the force error of NequIP and Allegro \citep{harari2026beyond}, and we tested whether this transfers to the eSEN backbone.

On OMol25 $400$k, replacing AdamW with SOAP in a matched grid lowered the force MAE by $25.6\%$ for the dense model and by $23.4\%$ for RAL ($\lambda_{2,3,4} = 0.5, 0.7, 0.9$). The force MAE increase from the same truncation therefore grew from $+3.56\%$ under AdamW to $+6.73\%$ under SOAP ($1.9\times$); the $+3.56\%$ is the AdamW reference run repeated in this comparison, while the separate anchor of Table~\ref{tab:main_full} gives $+3.25\%$. The forward speedup above one per $1\%$ of force MAE increase fell from $0.12$ to $0.073$. SOAP also lowered $\Shard$ at fixed $\lambda$ from $0.405$ to $0.365$; the $0.405$ is the same re-run anchor, and the separate checkpoint of Table~\ref{tab:predictor} gives $0.410$. Table~\ref{tab:optim} repeats the comparison on OMol25 $4$M. On this scale, with a matched $85$k-step budget, SOAP lowered the force MAE by $19.4\%$ for the dense model and by $18.4\%$ for RAL, and the force MAE increase from truncation grew from $+1.74\%$ under AdamW to $+3.04\%$ under SOAP, the same trend as on $400$k.

\begin{table}[h]
\centering
\small
\caption{Optimizer comparison on OMol25 $4$M on a matched budget of $85k$ steps. Force MAE in meV/\Ang{} on the full validation split ($2.76$M structures), EMA weights, evaluated in bf16 autocast. Column headings give the learning rate (LR) and the step budget; the two columns use different budgets and are not comparable with each other. $\Delta F$ is relative to the dense $\mathrm{O}(3)$ model trained with the same optimizer and budget.}
\label{tab:optim}
\begin{tabular}{lrr}
\toprule
model & AdamW, LR $1.13\times10^{-3}$ & SOAP, LR $3.39\times10^{-3}$ \\
\midrule
dense $\mathrm{O}(3)$ model & 12.272 & 9.891 \\
RAL, $\lambda_{2,3,4}{=}0.5,0.7,0.9$ & 12.486 & 10.192 \\
\midrule
$\Delta F$ vs. dense $\mathrm{O}(3)$ model & $+1.74$ & $+3.04$ \\
\bottomrule
\end{tabular}
\end{table}

SOAP's optimizer state was $824$ MB at $16.9$M parameters, $12.8$ times the model weights and $6.4$ times the $129$ MB state of AdamW. The four $3840 \times 128$ radial-MLP output layers held $56\%$ of it, $113$ MB each for the $3840 \times 3840$ left preconditioner and its eigenbasis; limiting the preconditioned dimension to below $3840$ reduces the state to $373$ MB. At $6500$ atoms per GPU batch, the state was $1.7\%$ of the $21$ GB peak allocation of the dense $\mathrm{O}(3)$ model trained with activation checkpointing and $0.9\%$ of the $42$ GB peak of the RAL (phase B) runs trained without it.

\section{Molecular Dynamics}
\label{app:mol_dynamics}

\begin{figure}[ht]
    \centering
    \includegraphics[width=\linewidth]{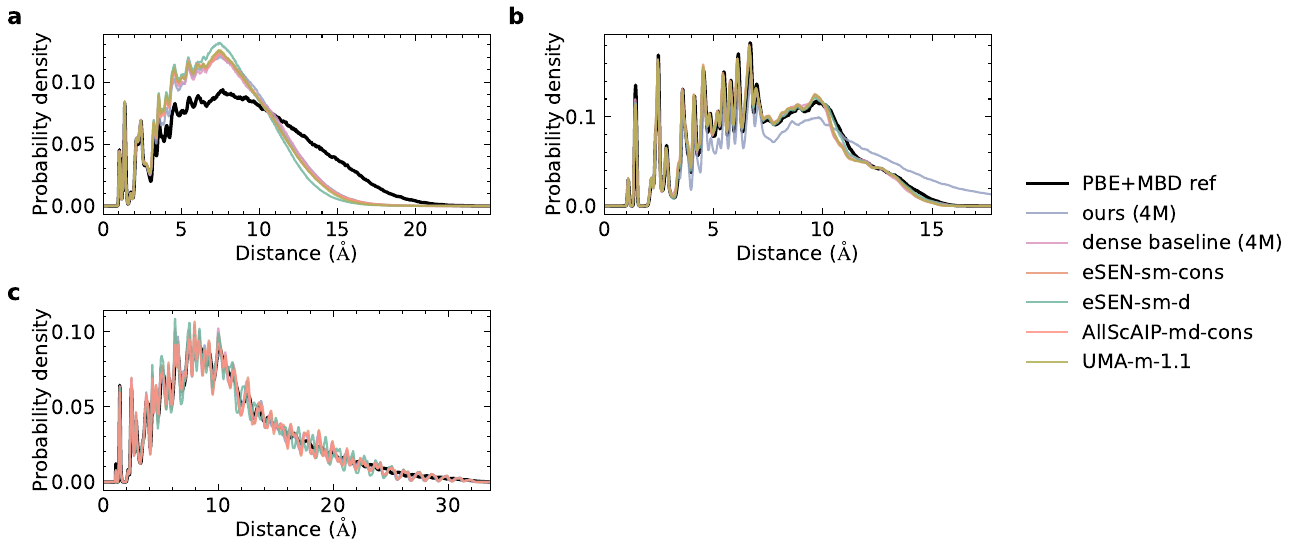}
    \caption{\textbf{Zero-shot MD on MD22: radial distribution h(r)}. \textbf{(a)} AT-AT-CG-CG; \textbf{(b)} buckyball-catcher, \textbf{(c)} double-walled nanotube.}
    \label{fig:app_md22}
\end{figure}

Following \citet{qu2026allscaip,Chmiela2023}, we assess molecular-dynamics predictions under distribution shift using zero-shot NVT simulations of seven MD22 molecules. Figure~\ref{fig:app_md22} shows the results for the three molecules not included in Figure~\ref{fig:md22_results}. The one exception is the buckyball catcher (Figure~\ref{fig:app_md22}) RAL releases the C$_{60}$ guest within the $50$\,ps trajectory, with a host--guest centre-of-mass distance of $9.7 \pm 0.6\,\Ang$ against $5.3 \pm 0.2\,\Ang$ in the reference and $5.3 \pm 0.3\,\Ang$ for the matched dense model, which keeps the guest bound. This failure follows from the learned band boundaries: $96\%$ of the cross-fragment edges of this system are longer than the outer boundary of $3.54\,\Ang$, so the dispersion-bound host--guest contact is evaluated at dipole resolution only. Because the boundaries were learned on OMol25, where such contacts are rare, the penalty weights or the boundaries should be re-validated before RAL is applied to non-covalent complexes.

\begin{figure}[ht]
    \centering
    \includegraphics[width=1.0\linewidth]{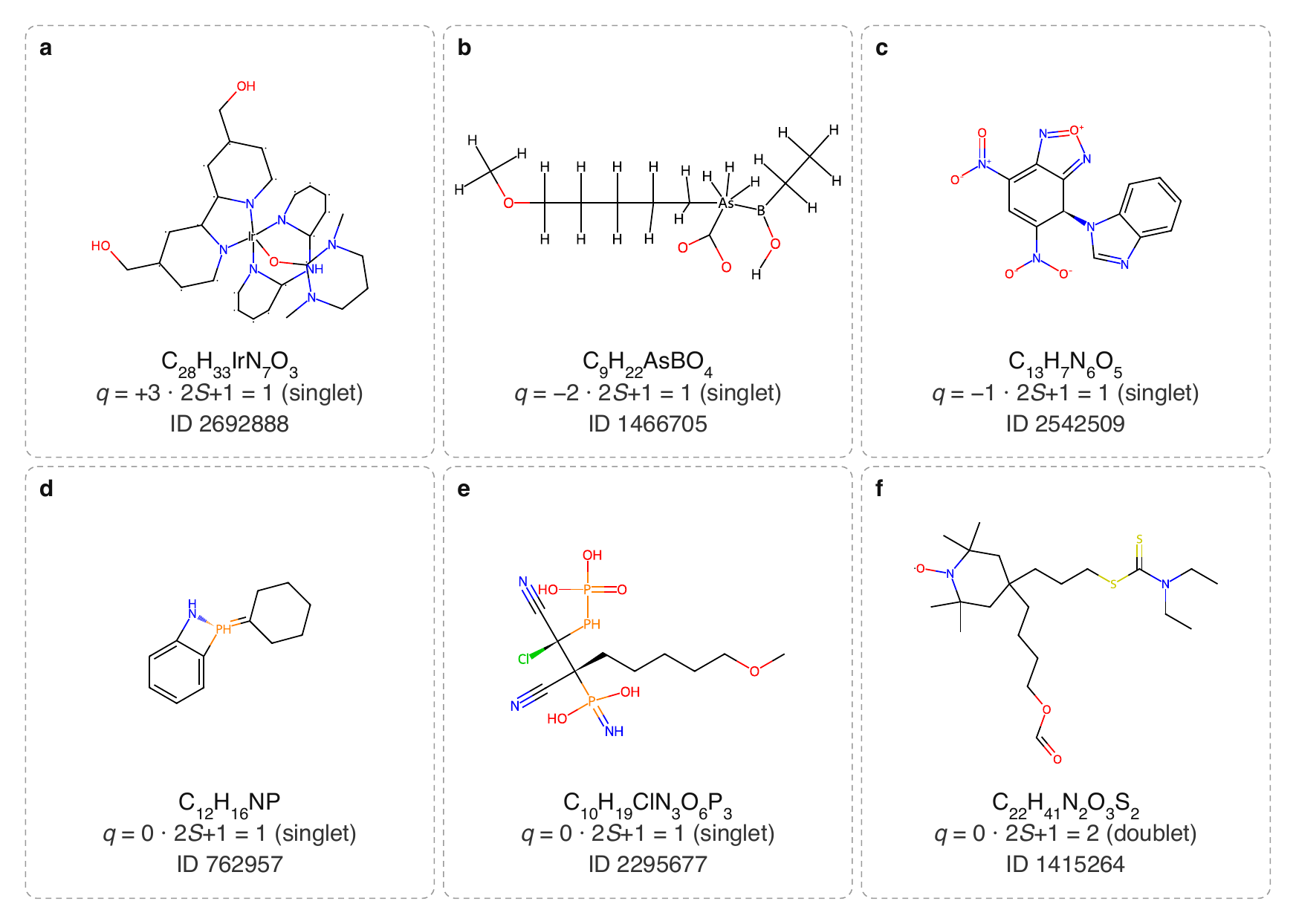}
    \caption{The six OMol25 validation molecules used in the NVE simulations of Figure~\ref{fig:nve_conser}, with molecular formula, total charge $q$, spin multiplicity $2S+1$, and OMol25 identifier (ID).
    \textbf{a} Iridium complex; 
    \textbf{b} Dianion containing arsenic and boron;
    \textbf{c} Anion with fused aromatic rings;
    \textbf{d} $\lambda^5$-Phosphorane with the phosphorous in the ring (\textbf{1});
    \textbf{e} Neutral phosphoric acid organic analogue;
    \textbf{f} Nitroxide radical (TEMPO analogue);
    The structures were perceived from the three-dimensional geometries with RDKit. For \textbf{a} and \textbf{b}, bond orders could not be assigned and only the connectivity is drawn.}
    \label{fig:omol_molecules}
\end{figure}

\begin{figure}[ht]
      \centering
      \includegraphics[width=0.45\linewidth]{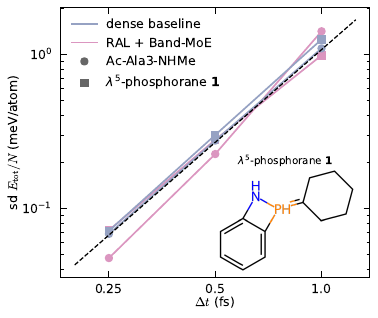}
      \caption{Time-step dependence of the energy fluctuation in NVE molecular dynamics at 2000 K with the conservative models. Standard deviation of the total energy per atom over 20 ps at time steps of $0.25$, $0.5$ and $1.0$ fs for Ac-Ala3-NHMe and the $\lambda^5$-phosphorane \textbf{1} (Figure~\ref{fig:omol_molecules}d). The dashed line is proportional to $dt^2$. The fitted exponents are $2.00$ and $2.06$ for the dense baseline and $2.45$ and $1.89$ for RAL + Band-MoE (Ac-Ala3-NHMe and \textbf{1}, respectively).}
      \label{fig:nve_dt}
  \end{figure}

\section{Variation across random seeds}
\label{app:energy_noise}

To measure the noise, we trained the dense $\mathrm{O}(3)$ model five times on the first $400$k structures of the $4$M OMol25 training split, changing only the random seed for parameter initialization and data order. All other settings, including $30$k steps on $4\times$H100, $6500$ atoms per GPU batch, the SOAP optimizer \citep{vyas2025soap} with learning rate $2.4\times10^{-3}$ and weight decay $10^{-3}$, a cosine learning-rate schedule, BF16, and equal loss weights on the energy per atom and on the forces, were kept constant. We evaluated the EMA weights (decay $0.999$) in FP32 on the same $500{,}000$ structures, drawn uniformly without replacement from the OMol25 validation split ($2.76$M structures). We repeated the same five-seed analysis with AdamW to test whether the observed run-to-run variation was specific to SOAP.

\begin{table}[ht]
\centering
\small
\caption{Run-to-run variation across five random seeds for SOAP and AdamW. The $95\%$ threshold is $t_{0.975,4}\sqrt{2},\mathrm{CV}$, the approximate single-run relative difference required to exceed the observed seed-to-seed variation.}
\label{tab:seed_noise}
\setlength{\tabcolsep}{5pt}
\begin{tabular}{llrrrr}
\toprule
optimizer & metric & mean $\pm$ sd & CV & range / mean & $95\%$ threshold \\
\midrule
\multirow{3}{*}{SOAP}
& $F$ MAE (meV/\Ang)       & $13.20 \pm 0.09$  & $0.66\%$ & $1.55\%$ & $2.6\%$ \\
& $E$/atom MAE (meV)       & $2.94 \pm 0.06$   & $2.01\%$ & $4.26\%$ & $7.9\%$ \\
& $E$/structure MAE (meV)  & $178.3 \pm 4.9$   & $2.73\%$ & $6.51\%$ & $10.7\%$ \\
\midrule
\multirow{5}{*}{AdamW}
& $F$ MAE (meV/\Ang)       & $17.556 \pm 0.111$ & $0.63\%$ & $1.68\%$ & $2.5\%$ \\
& $E$/atom MAE (meV)       & $4.231 \pm 0.068$  & $1.60\%$ & $4.31\%$ & $6.3\%$ \\
& $E$/structure MAE (meV)  & $264.32 \pm 4.15$  & $1.57\%$ & $3.57\%$ & $6.2\%$ \\
& median $E$/atom (meV)    & $0.876 \pm 0.014$  & $1.64\%$ & $3.71\%$ & $6.4\%$ \\
\bottomrule
\end{tabular}
\end{table}

With SOAP, force MAE was $13.20 \pm 0.09,\text{meV}/\Ang$ (CV $0.66\%$), while energy MAE was $2.94 \pm 0.06,\text{meV}$/atom (CV $2.01\%$). The corresponding 95\% single-run detection thresholds were $2.6\%$ for force and $7.9\%$ for energy. AdamW showed the same pattern: force MAE was $17.556 \pm 0.111,\text{meV}/\Ang$ (CV $0.63\%$) and energy MAE was $4.231 \pm 0.068,\text{meV}$/atom (CV $1.60\%$), giving thresholds of $2.5\%$ and $6.3\%$, respectively. Validation sampling explains only a small fraction of this variance, so the spread is dominated by training noise.

Force MAE is therefore the primary comparison metric in this work. Across both optimizers, single-run force differences below roughly $2.5\%$ and energy differences below roughly $6$--$8\%$ should be interpreted cautiously.

\section{Inference throughput}
\label{app:oom_study}

Table~\ref{tab:throughput} lists the inference throughput of RAL and of published models for batches of $1000$ to $128{,}000$ atoms, and the batch size at which each model ran out of memory.

\begin{table}[t]
\centering
\caption{Inference throughput (atoms/s) versus atoms per batch. OOM: out of memory at that batch size; ``--'': not run due to OOM. Measured on $1\times$ NVIDIA H100 (80GB) with a fp32 precision on a OMol25 validation systems packed into one batch. $4k$ and $8k$ values differ from Table~\ref{tab:main} as measured on different hardware.}
\label{tab:throughput}
\resizebox{\textwidth}{!}{%
\begin{tabular}{lrrrrrrrrr}
\toprule
 & & \multicolumn{8}{c}{atoms per batch} \\
\cmidrule(lr){3-10}
model & parameters & 1k & 2k & 4k & 8k & 16k & 32k & 64k & 128k \\
\midrule
RAL + Band-MoE (OMol25 $4$M) & 17M & 24,683 & 27,557 & 32,074 & 34,869 & 35,874 & 32,066 & OOM & -- \\
\midrule
eSEN-sm-direct \citep{fu2025esen} & 6M & 30,519 & 36,340 & 41,966 & 43,962 & 45,672 & 43,603 & 46,130 & OOM \\
eSEN-sm-cons & 6M & 12,742 & 13,557 & 15,732 & OOM & -- & -- & -- & -- \\
eSEN-md-direct & 51M & 6,555 & 6,996 & 7,387 & 7,401 & 7,366 & OOM & -- & -- \\
\midrule
AllScAIP-md-direct \citep{qu2026allscaip} & 87M & 14,134 & 13,903 & 11,598 & OOM & -- & -- & -- & -- \\
AllScAIP-md-cons & 86M & 5,423 & 5,537 & OOM & -- & -- & -- & -- & -- \\
\midrule
UMA-s-1.1 \citep{wood2025uma} & 147M & 8,269 & 6,214 & 5,480 & OOM & -- & -- & -- & -- \\
UMA-s-1.2.1 & 291M & 7,959 & 6,841 & 5,388 & OOM & -- & -- & -- & -- \\
UMA-m-1.1 & 1397M & 1,604 & OOM & -- & -- & -- & -- & -- & -- \\
\midrule
MACE-OMol-0-XL \citep{batatia2022mace} & 52M & 911 & 1,740 & 2,620 & 2,834 & OOM & -- & -- & -- \\
MACE-POLAR-1-S \citep{batatia2026macepolar} & 8M & 1,773 & 10,785 & 11,324 & 10,149 & OOM & -- & -- & -- \\
MACE-POLAR-1-M & 15M & 1,600 & 5,721 & 6,035 & OOM & -- & -- & -- & -- \\
\bottomrule
\end{tabular}%
}
\end{table}

\section{Proofs}
\label{app:proofs}

Let $\Lmax$ denote the global maximum degree and $C$ the number of channels per degree. The feature space is $V \coloneqq \bigoplus_{\ell=0}^{\Lmax} \mathbb{R}^{(2\ell+1)\times C}$, and a feature $x = \bigoplus_{\ell} x_\ell \in V$ is decomposed into its degree-$\ell$ blocks $x_\ell$. The atomic positions are $\mathbf{r} = (\mathbf{r}_1, \dots, \mathbf{r}_N) \in (\mathbb{R}^3)^N$, the joint space is $X \coloneqq V \times (\mathbb{R}^3)^N$, and $r_{ij} \coloneqq \|\mathbf{r}_i - \mathbf{r}_j\|$ denotes the length of the edge $(i,j)$. A rotation $Q \in \mathrm{SO}(3)$ acts on $V$ through the degree-$\ell$ Wigner matrices $D^{(\ell)}(Q) \in \mathbb{R}^{(2\ell+1)\times(2\ell+1)}$ in the real spherical-harmonic basis, $Q \cdot x \coloneqq \bigoplus_{\ell} D^{(\ell)}(Q)\, x_\ell$, which are orthogonal, $D^{(\ell)}(Q)^{-1} = D^{(\ell)}(Q)^{\mathrm{T}}$ \citep{passaro2023escn}; it acts on positions as $Q \cdot \mathbf{r}_n \coloneqq Q\mathbf{r}_n$ and on $X$ as $Q \cdot (x, \mathbf{r}) \coloneqq (Q \cdot x, (Q\mathbf{r}_1, \ldots, Q\mathbf{r}_N))$. For each degree $\ell$, a gate is a scalar function $c_\ell : X \rightarrow \mathbb{R}$, and the gated map $G : X \rightarrow V$ is
\begin{equation}
\label{eq:gated_map}
G(x, \mathbf{r}) \coloneqq \bigoplus_{\ell} c_\ell(x, \mathbf{r})\, x_\ell .
\end{equation}
The statements below also hold for channel-wise gates $c_\ell : X \rightarrow \mathbb{R}^C$, with the scalar product replaced by right multiplication by $\operatorname{Diag}(c_\ell(x, \mathbf{r}))$, because left multiplication by $D^{(\ell)}(Q)$ acts on the degree axis of $x_\ell$ and right multiplication by a diagonal matrix on its channel axis.

\begin{lemma}[Equivariance]
\label{lem:equivariance}
The gated map $G$ of Equation~\eqref{eq:gated_map} is $\mathrm{SO}(3)$-equivariant, $G(Q \cdot (x, \mathbf{r})) = Q \cdot G(x, \mathbf{r})$ for all $Q \in \mathrm{SO}(3)$ and all $(x, \mathbf{r}) \in X$, if and only if $c_\ell(Q \cdot (x, \mathbf{r})) = c_\ell(x, \mathbf{r})$ for every $\ell$, every $Q \in \mathrm{SO}(3)$, and every $(x, \mathbf{r}) \in X$ with $x_\ell \neq 0$.
\end{lemma}

\begin{proof}[Proof of Lemma~\ref{lem:equivariance}]
Fix $Q$ and $(x, \mathbf{r})$. Because a scalar commutes with the linear map $D^{(\ell)}(Q)$, the degree-$\ell$ block of $G(Q \cdot (x, \mathbf{r})) - Q \cdot G(x, \mathbf{r})$ equals $\big(c_\ell(Q \cdot (x, \mathbf{r})) - c_\ell(x, \mathbf{r})\big)\, D^{(\ell)}(Q)\, x_\ell$. If the gates are invariant, this block vanishes for every $\ell$, also when $x_\ell = 0$, so $G$ is equivariant. Conversely, if $G$ is equivariant, the block vanishes for every $(x, \mathbf{r})$; for $x_\ell \neq 0$ the vector $D^{(\ell)}(Q)\, x_\ell$ is nonzero because $D^{(\ell)}(Q)$ is invertible, so the scalar factor must vanish, which is the invariance condition.
\end{proof}

\begin{corollary}[Radial gating is equivariant]
\label{cor:radial_gate}
If $c_\ell(x, \mathbf{r}) \coloneqq g_\ell(r_{ij})$ for an edge $(i, j)$, where $g_\ell : \mathbb{R}_{>0} \rightarrow \mathbb{R}$ is any function, in particular the radial gate of Equation~\eqref{eq:gate}, then $G$ is $\mathrm{SO}(3)$-equivariant.
\end{corollary}

\begin{proof}[Proof of Corollary~\ref{cor:radial_gate}]
Since $Q^{\mathrm{T}} Q = I$, $c_\ell(Q \cdot (x, \mathbf{r})) = g_\ell(\|Q\mathbf{r}_i - Q\mathbf{r}_j\|) = g_\ell(\|\mathbf{r}_i - \mathbf{r}_j\|) = c_\ell(x, \mathbf{r})$ for every $\ell$, so the condition of Lemma~\ref{lem:equivariance} holds.
\end{proof}

\begin{proposition}[Masking-reduction equivalence]
\label{prop:exact}
Fix an edge with active degrees $\{0, \dots, k\}$ and gate values $g_0, \dots, g_k$. The degree-$\ell \le k$ outputs of the masked computation, in which the edgewise computation at $\Lmax$ is evaluated and every degree above $k$ is set to zero after every operation, equal the outputs of the degree-$k$ operator, which is the same computation under the following parameter restriction: orders $|m| > k$ are dropped; each remaining per-$|m|$ linear map is restricted to degrees $\ell = |m|, \dots, k$ on its input and on its output; the $m = 0$ map is additionally restricted to the activation-gate scalar rows of degrees $1, \dots, k$; the radial MLP keeps the output rows of the remaining $(m, \ell)$ pairs; and the same gate values $g_\ell$ multiply the remaining degrees. The identity holds for the forward values and for the gradients with respect to the remaining inputs and parameters, and in the masked computation the gradients of all discarded entries vanish.
\end{proposition}

\begin{proof}[Proof of Proposition~\ref{prop:exact}]
Each per-$|m|$ linear map acts on the degrees of that order, so setting the input degrees $\ell > k$ to zero removes the corresponding columns and masking the output degrees removes the corresponding rows, which leaves exactly the restricted map; under the reflection-symmetric restriction this is the leading sub-block of $W_1$, and otherwise the same restriction applies to $W_1$ and $W_2$ separately. The $m = 0$ map has a second output section of activation-gate scalars indexed by degree, which is restricted to $\ell = 1, \dots, k$ in the same way, and the radial MLP produces coefficients indexed by $(m, \ell, c)$ that act diagonally on the corresponding features, so keeping $\ell \le k$ selects the matching output rows. The Wigner rotations are block-diagonal in $\ell$ and the gate values act degreewise, so both commute with the restriction, and because the mask is reapplied after every operation, the bias and activation-gate entries of the discarded degrees, which produce output independently of the input, are set to zero downstream, which gives the vanishing gradients. Every restriction is a linear projection and composition preserves the identity, so the vector-Jacobian products of all remaining quantities are identical.
\end{proof}

\subsection{Gate support and nested radii}
\label{app:gateshape}

Stage B evaluates degrees $0, \dots, k_e$ on each edge and skips the rest. This computation equals the masked computation only if the radial gate is exactly zero beyond its gate radius, $g_\ell(r) = 0$ for $r \ge R_\ell$, and if the gate radii are nested within each block, $R_1 \ge R_2 \ge \dots \ge R_{\Lmax}$. Because $g_0 \equiv 1$ and the radius floor sets $R_1 \ge 6.5\,\Ang$, degrees $0$ and $1$ are never skipped, but nothing orders $R_2, \dots, R_{\Lmax}$. A sigmoid gate, $g_\ell(r) = \mathrm{sigmoid}((R_\ell - r)/\tau)$, is positive at every distance, so a threshold of zero skips nothing and a threshold of one half drops half of the degree-$\ell$ contribution at $r = R_\ell$, a jump at which the force $-\partial E / \partial \mathbf{x}$ is undefined; a direct force head does not differentiate through this jump, but the predicted energy keeps it. The radial gate of Equation~\eqref{eq:gate} is zero for $r \ge R_\ell$ and positive for $r < R_\ell$, so skipping at threshold zero removes only exact zeros. Replacing the sigmoid gate by Equation~\eqref{eq:gate} reduced the difference between the masked and the degree-$k$ features from $4.5\%$ to $1.4\times10^{-6}$ and made the energy $C^2$ instead of discontinuous at every gate radius.

\subsection{Non-nested radii}
\label{app:nonnested}

The degree-$k$ operator requires the active degrees to be $\{0, \dots, k\}$, so each edge is assigned the largest such run, $k_e = \max\{k : g_\ell(r_e) > 0\ \forall\, \ell \le k\}$. If the gate radii are nested, this set is exactly the set of active degrees and Proposition~\ref{prop:exact} applies. If they are not, the degree-$k_e$ operator drops a degree $\ell'$ with a positive gate only on edges with $r_e \ge R_\ell$ for some $\ell < \ell'$, so the dropped gate value is at most $\sigma_5\big((R_{\ell'} - R_\ell)/w_{\ell'}\big)$. The bucket assignment is made independently in each block, so nesting has to hold per block: of the $77$ runs of Appendix~\ref{app:radii}, the $36$ that use the deployed gate shape ($33$ molecular, $3$ periodic; floored dipole, $r^{\text{floor}}_1 = 6.5\,\Ang$) are nested in every block in $25$ cases, and in the remaining $11$ the non-nesting is confined to the last block in every case, and to the last block alone in $9$. The bound never exceeded $6.2\times10^{-3}$: at most $3.0\%$ of the OMol25 validation edges lose one degree in one block, at a mean dropped gate value of $0.0006$. Stage B trains with the deployed assignment, so only the transition from Stage A2 to Stage B can change the output.

\section{Hyperparameters}
\label{app:hparams}

Table~\ref{tab:hparams} lists the training settings of the reported runs. 

\begin{table}[t]
\centering
\caption{Training settings. All runs use four blocks, $128$ channels, $\Lmax=m_{\max}=4$, a $6\,\Ang$ cutoff, and $256$ maximum neighbors. Shared settings are AdamW, weight decay $10^{-3}$, gradient clipping $100$, EMA $0.999$, energy and force loss weights $30$ each, BF16, and a cosine learning-rate schedule. Forces are predicted directly unless stated otherwise. Paired entries give dense/RAL values. RAL uses the reflection-symmetric restriction and staged training: A uses radial gates, and B uses Band-MoE with frozen boundaries derived from Stage A1. ``--'' denotes not applicable or unspecified.}
\label{tab:hparams}
\begin{tabular}{@{}lccc@{}}
\toprule
 & $400$k runs & Dense/RAL, $102$M & Dense/RAL, $4$M \\
\midrule
Training data
 & $400$k per domain & $102$M & $4$M \\
Total steps
 & $30$k & $200$k & $200$k \\
Hardware
 & $4\times$H200 & $128\times$GH200 & $8\times$GH200 \\
Atoms per GPU
 & $6500$/$4500$\textsuperscript{a}
 & $2300$ & $2300$/$6500$ \\
Base LR
 & $8\times10^{-4}$
 & $2\times10^{-3}$
 & \makecell{$10^{-3}$ /\\ $1.13\times10^{-3}$} \\
Warmup
 & --
 & \makecell{$0.1$; $0.2$\\(RAL: Stage A)}
 & \makecell{$0.01$; $0.2$\\(RAL: Stage A)} \\
Final LR
 & -- & $1\%$ of peak
 & \makecell{$1\%$ of peak /\\ $1\%$ of base} \\
Activation checkpointing
 & off & \makecell{off /\\ A on, B off}
 & \makecell{on /\\ A on, B off} \\
Reflection restriction
 & no & no/yes & optional/yes \\
Parameters (M)
 & $22.8$ & $22.8$/$16.9$
 & \makecell{$22.8$ or $16.9$ /\\ $16.9$} \\
\midrule
\multicolumn{4}{@{}l}{\textit{Radial-gate settings; not used by dense models}} \\
Stage A1 steps
 & $5$k & $10$k & $5$k \\
Penalty ramp (steps)
 & $3000$ & $2000$ & $1000$ \\
$\lambda_{1,2,3,4}$
 & \multicolumn{3}{c}{$[0,0.5,0.7,0.9]$} \\
Widths $w_{1,2,3,4}$
 & \multicolumn{3}{c}{$[0.5,2,2,2]\,\Ang$} \\
Radius floor
 & \multicolumn{3}{c}{$R_1\geq6.5\,\Ang$} \\
\midrule
\multicolumn{4}{@{}l}{\textit{Band-MoE settings; RAL only}} \\
Stage B starts at
 & -- & $40$k & $\{40,60,100\}$k \\
Stage B peak LR
 & -- & $1.81\times10^{-3}$
 & $\{0.8,0.6\}\times$ base \\
Expert degrees
 & -- & $\{1,2,4\}$ & $\{1,2,4\}$ \\
Transition width
 & -- & $0.15\,\Ang$ & $0.15\,\Ang$ \\
\bottomrule
\end{tabular}

\smallskip
\raggedright
\textsuperscript{a}OMol25/OMat24.
The $400$k runs are reported in Table~\ref{tab:main_full}.
\end{table}

\section{Synthetic validation}
\label{app:synthetic}

The training datasets do not specify how the contribution of each spherical-harmonic degree depends on distance. We therefore construct a synthetic target with a prescribed distance dependence for each degree and test whether the radial gates recover the ordering of these ranges.

The degree-$\ell$ content of the target has the range $\xi_\ell = \xi_0 \kappa^\ell$ with $\xi_0 = 4.0\,\Ang$ and $\kappa = 0.7$:
\begin{equation}
M_i^{(\ell)} = \sum_{j} e^{-r_{ij}/\xi_\ell}\,\mathrm{env}(r_{ij})\, Y_\ell(\hat{\mathbf{r}}_{ij}), \qquad E = \sum_{i,\ell} a_\ell \bigl\|M_i^{(\ell)}\bigr\|^2,
\label{eq:synth}
\end{equation}
where $Y_\ell$ denotes the real spherical harmonics of degree $\ell$, $\mathrm{env}(r) = \tfrac12(1 + \cos(\pi r / r_c))$ with $r_c = 5.0\,\Ang$, and $a_\ell = 1$; the forces are the analytic gradient of $E$, and the exponential is the only term that couples $\ell$ to $r$. Each system has $28$ atoms in a $5.5\,\Ang$ box, rejection-sampled with a minimum separation of $0.9\,\Ang$, with $64$ training and $48$ validation systems per seed. The model is a two-layer tensor-field network implemented in e3nn \citep{geiger2022e3nn}, trained in three variants that differ only in the gate radii: dense ($g_\ell \equiv 1$ for every degree), uniform $\Lmax{=}k$ ($g_\ell \equiv 1$ for $\ell \le k$), and RAL with every gate radius initialized at $R_\ell = r_c$, so that any ordering must be learned.

In FP64 the model is exactly equivariant ($\Delta E = 0$, force residual $1.5\times10^{-16}$), and finite-difference forces match the autograd forces to $1.1\times10^{-8}$ across a gate radius. The gate radii were unordered in every seed at $\lambda = 0$ and ordered in every seed at $\lambda \ge 0.05$, moving by up to $1.85\,\Ang$ from the initialization (Table~\ref{tab:synth}); the penalty weight sets the absolute radii, while the ordering is the property of the target that training recovers. At $\lambda = 0.15$, RAL used $34.3\%$ fewer GFLOP than the dense variant at $1.25\%$ higher force MAE ($0.813$ vs. $0.803$; $t = 0.21$, $n = 3$), and its force MAE was $15.5\%$ lower than that of uniform $\Lmax{=}2$ ($t = -2.78$) and $32.5\%$ lower than that of uniform $\Lmax{=}3$ ($t = -8.27$). We report forces only, because the loss weights the forces $30{:}1$ over the energies, and the energy is not learned at this weighting.

\begin{table}[t]
\centering
\small
\caption{Synthetic validation on the validation systems, three seeds (mean $\pm$ standard deviation). $R_{1,2,3,4}$: gate radii averaged over blocks per degree; ordered seeds: seeds in which $R_1 > R_2 > R_3 > R_4$; RAL is initialized at $R_\ell = r_c = 5.0\,\Ang$. The last column gives the change in force MAE and in GFLOP relative to the dense variant. Ord. denotes ordered; unif denotes uniform}
\label{tab:synth}
\begin{tabular}{lcccrr}
\toprule
model & $R_{1,2,3,4}$ (\Ang) & ord. seeds & $F$ MAE & GFLOP & $\Delta F$ / $\Delta$gflop v dense \\
\midrule
dense & -- & -- & $0.803 \pm 0.068$ & 1.926 & -- \\
unif. $\Lmax{=}1$ & -- & -- & $1.195 \pm 0.072$ & 0.521 & $+48.9\%$ / $-72.9\%$ \\
unif. $\Lmax{=}2$ & -- & -- & $0.962 \pm 0.078$ & 0.967 & $+19.9\%$ / $-49.8\%$ \\
unif. $\Lmax{=}3$ & -- & -- & $1.204 \pm 0.065$ & 1.443 & $+50.0\%$ / $-25.1\%$ \\
\midrule
RAL, $\lambda{=}0$ & 5.20, 5.30, 5.26, 5.32 & 0/3 & $0.834 \pm 0.172$ & 1.815 & $+3.9\%$ / $-5.7\%$ \\
RAL, $\lambda{=}0.02$ & 5.28, 5.25, 5.17, 4.89 & 1/3 & $0.851 \pm 0.198$ & 1.751 & $+6.0\%$ / $-9.1\%$ \\
RAL, $\lambda{=}0.05$ & 5.29, 5.23, 4.98, 4.32 & 3/3 & $0.939 \pm 0.173$ & 1.635 & $+17.0\%$ / $-15.1\%$ \\
RAL, $\lambda{=}0.15$ & 5.17, 4.92, 3.97, 3.15 & 3/3 & $0.813 \pm 0.051$ & 1.265 & $+1.25\%$ / $-34.3\%$ \\
\bottomrule
\end{tabular}
\end{table}

\section{Learned radii}
\label{app:radii}

\begin{figure*}[t]
\centering
\begin{subfigure}[b]{0.38\textwidth}
    \centering
    \includegraphics[width=\textwidth,keepaspectratio]{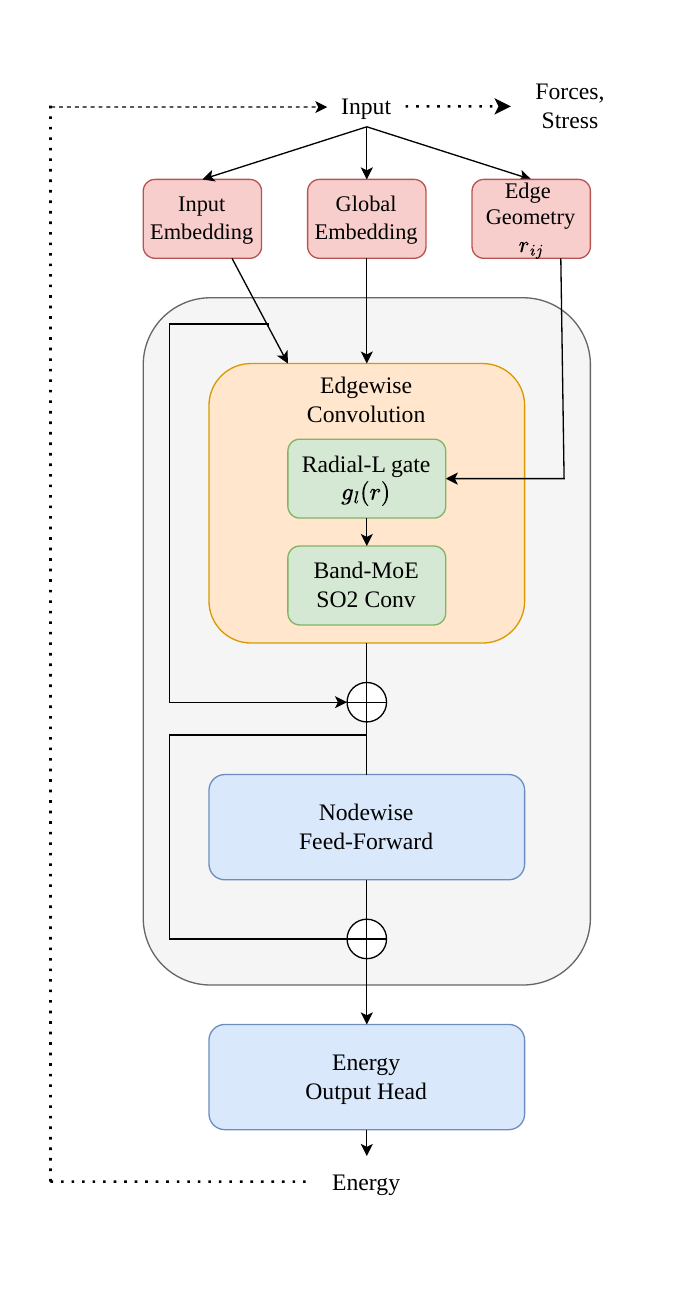}
    \caption{}
    \label{fig:arch}
\end{subfigure}
\hfill
\begin{minipage}[b]{0.58\textwidth}
    \begin{subfigure}[b]{\textwidth}
        \centering
        \includegraphics[width=\textwidth,height=10cm,keepaspectratio]{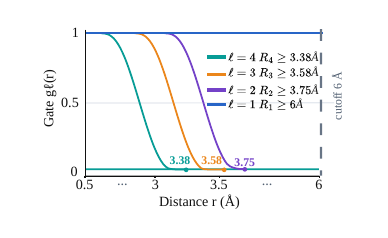}
        \caption{}
        \label{fig:gates}
    \end{subfigure}
    \vspace{4pt}
    \begin{subfigure}[b]{\textwidth}
        \centering
        \begin{tikzpicture}
        \begin{axis}[
          width=\textwidth, height=3.8cm,
          ybar, bar width=6pt,
          xlabel={degree $\ell$},
          ylabel={edges [\%]},
          xtick={1,2,3,4}, xmin=0.4,
          xmax=4.6, ymin=0, ymax=100,
          tick label style={font=\scriptsize},
          label style={font=\scriptsize},
          nodes near coords,
          every node near coord/.append style={font=\tiny},
        ]
        \addplot[fill=blue!35]
            coordinates {(1,100) (2,38)
                (3,34) (4,31)};
        \end{axis}
        \end{tikzpicture}
        \caption{}
        \label{fig:frac}
    \end{subfigure}
\end{minipage}
\caption{Learned radial gates and their effect on the active spherical-harmonic coefficients. \textbf{(a)} Edgewise computation of eSEN with the radial gate $g_\ell(r_{ij})$ and the Band-MoE router, which take the edge length $r_{ij}$ as an additional input. \textbf{(b)} Learned radial gates on OMol25 $400$k: $g_1 = 1$ within the cutoff, and $g_\ell$ for $\ell \ge 2$ reaches zero at $3$--$3.5\,\Ang$. \textbf{(c)} Share of OMol25 validation edges ($500$ systems) with a nonzero gate per degree, computed from the $4$M AdamW RAL gate radii; on average $11.1$ of $25$ coefficients per edge are active ($55.8\%$ fewer).}
\label{fig:radii_panels}
\end{figure*}

The gate radii are learned independently, yet the block-mean ordering $R_1 > R_2 > R_3 > R_4$ held in $70$ of the $77$ runs at $\Lmax = 4$, and in all $29$ runs at $400$k and above; the seven exceptions are all in the $40$k screen. In runs without the radius floor ($\lambda_1 = 0.001$) and with $\lambda_{2,3,4} = [1.5, 2.1, 2.7]$, the gate radii averaged over blocks were $[6.23, 3.47, 3.28, 3.03]\,\Ang$ on OMol25 $400$k and $[6.15, 4.00, 3.76, 3.64]\,\Ang$ on OMat24 $400$k (Figure~\ref{fig:gates}). Because $R_1$ lay close to the $6.0\,\Ang$ cutoff, the final configuration sets $r^{\text{floor}}_1 = 6.5\,\Ang$; the floor is applied in every forward pass, so $g_1 \equiv 1$ on every edge within the cutoff from the start of Stage A1.

The gate radii also depend on the block and on the domain. The following comparisons use the final Stage A runs on OMol25 $4$M and OMat24 $1$M, both with the radius floor applied. On OMat24, the block-mean $R_2$ increased from $4.51$ to $4.95\,\Ang$ over the four blocks, and the number of active spherical-harmonic coefficients increased with it, while OMol25 showed no monotonic trend across blocks OMat24 edges are $1.13\times$ longer on average than OMol25 edges, which with the OMol25 gate radii would leave $16.9\%$ of the OMat24 edges at the full expansion; the OMat24 gate radii are $1.31\times$ larger, which raises this fraction to $38.7\%$, against $30.8\%$ on OMol25. The larger gate radii on OMat24 therefore offset its longer edges, and the two full-expansion fractions differ by $1.3\times$ instead of the $1.8\times$ implied by the edge lengths alone.

Over $1.81$M OMol25 validation edges from $500$ systems, the reduction in active spherical-harmonic coefficients was $55.7\%$, $52.7\%$, $56.1\%$, and $58.7\%$ in blocks $0$ to $3$. A uniform edge density ($\propto r^2$) predicts that degrees $2$, $3$, and $4$ are active on $24\%$, $21\%$, and $18\%$ of the edges, against the measured $38\%$, $34\%$, and $31\%$ (Figure~\ref{fig:frac}), because the lengths of the validation edges are concentrated at intermediate values (mean $4.07\,\Ang$).

\section{Releasead models' settings}
\label{app:settings}

\begin{table}[ht]
\centering
\caption{Training settings of the models compared in Fig.~\ref{fig:accuracy_vs_speed}. All baselines are official released checkpoints that we evaluated under one protocol (same OMol25 validation split, same hardware). Settings are taken from the respective papers and repository.}
\label{tab:baseline_settings}
\resizebox{\textwidth}{!}{%
\begin{tabular}{lcccccc}
\toprule
model & params & training data & optimizer / schedule & global batch size & budget & force head \\
\midrule
eSEN-sm-d    & 6.3M  & OMol25 all & AdamW, cosine & 89.6k atoms & 12 epochs & direct \\
eSEN-sm-cons & 6.3M  & OMol25 all & AdamW, cosine & 89.6k atoms & 12 epochs & conservative \\
eSEN-md-d    & 50.7M & OMol25 all & AdamW, cosine & 89.6k atoms & 12 epochs & direct \\
UMA-s-1.1    & 150M (6M active) & UMA-1.1 data & AdamW, cosine & 88k atoms & 5+5 days, 128/256 H200 & direct + cons.\ fine-tune \\
UMA-s-1.2.1  & 290M (6M active) & UMA-1.2 data & AdamW, cosine & 88k atoms & 2+1 epochs & direct + cons.\ fine-tune \\
UMA-m-1.1    & 1.4B (50M active) & UMA-1.1 data & AdamW, cosine  & 44k atoms & 14+14 days & direct + cons.\ fine-tune \\
AllScAIP-md-d/cons & 87M/86M & OMol25 & not stated & not stated & 10 epochs & direct / cons. (from scratch)\\
MACE-omol-0-XL & 52M & OMol25 & AMSGrad Adam & not stated & not stated & conservative \\
MACE-POLAR-1-M & 15M &  & AMSGrad Adam & 256 structures & not stated & conservative \\
\midrule
ours (4M)   & 16.9M & OMol25 4M   & AdamW, cosine & 1500 atoms/GPU, 32 GPUs & 200k steps & direct \\
ours (102M) & 16.9M & OMol25 102M & AdamW, cosine & 2000 atoms/GPU, 128 GPUs & 200k steps & direct \\
\bottomrule
\end{tabular}}
\end{table}

\section{Transferability study}
\label{app:transfer}

For NequIP we start from the official NequIP-OAM-L and NequIP-OAM-XL OMat24 pre-training configurations~\citep{batzner2022nequip} and keep the model hyperparameters, loss, optimizer (AdamW, learning rate $5\times10^{-3}$), EMA, gradient clipping and per-GPU batch size unchanged. These configurations are designed for the full OMat24 dataset and control training with epoch-based ReduceLROnPlateau and early stopping (patience of 100 and 80 epochs), neither of which can trigger within our budget on the 1M-structure subset. We therefore train for a fixed number of optimizer steps on 4 GPUs (320 structures per step). For NequIP-L the official schedule then amounts to a constant learning rate, which we keep (19 epochs). NequIP-XL, which has $4.7\times$ more parameters, had not converged under this schedule after 19 epochs, so we train it for 38 epochs with a cosine decay to $10^{-6}$. EquFlashV2 follows its official recipe (OneCycleLR, 12 epochs). Within each pair, the dense and RAL models share every setting: RAL spends the first 15k steps (NequIP) or 3 epochs (EquFlashV2) learning the radii (phase A) and the remainder of the same budget training the Band-MoE model (phase B). All models are evaluated in fp32 on the full validation split.

\begin{table}[ht]
\centering
\caption{Training settings of the models compared in Tab.~\ref{tab:transferability}. Settings are taken from the respective papers and repository.}
\label{tab:transfer_settings}
\resizebox{\textwidth}{!}{%
\begin{tabular}{lcccccc}
\toprule
model & params & optimizer / schedule & global batch size & budget & precision & force head \\

\midrule
NequIP-L dense & 6.8M & AdamW, constant$^\dagger$ & 6k atoms & 19 epochs & tf32 & cons. \\
NequIP-L RAL & 6.8M & AdamW, constant$^\dagger$ & 6k atoms & 19 epochs & tf32 & cons. \\
NequIP-XL dense & 32.1M & AdamW, cosine & 6k atoms & 38 epochs & tf32 & cons. \\
NequIP-XL RAL & 32.1M & AdamW, cosine & 6k atoms & 38 epochs & tf32 & cons. \\
EquFlashV2  & 44.9M & AdamW, OneCycleLR & 4k atoms & 12 epochs & fp32 & cons. \\
EquFlashV2  & 44.9M & AdamW, OneCycleLR & 4k atoms & 12 epochs & fp32 & cons. \\
\bottomrule
\end{tabular}}
\vspace{2pt}
\footnotesize{$^\dagger$Official ReduceLROnPlateau schedule (patience 100 epochs), which never triggers within 19 epochs.}
\end{table}

\section{Optimized Inference Benchmark Across MLIPs}
\label{app:optim_inference}

Figure~\ref{fig:accuracy_vs_speed} compares publicly released MLIPs' checkpoints using the same inference configurations across all models, withoud additional model-specific optimizations. To address the potential impact of implementation choices on this comparison, we conduct an additional benchmark using the fastest configurations we identified for each model under a common inference workload.

\paragraph{Benchmark protocol.}
We benchmark all models on a single NVIDIA H100 using identical OMol25 validation batches, each containing different molecules of varying sizes and compositions, packed to approximately 6500 atoms as in Figure~\ref{fig:accuracy_vs_speed}. We retain the released weights and force-prediction modes, and evaluate the fastest compatible configurations using TF32, torch.compile, expert merging, and accelerated equivariant kernels where supported (Table~\ref{tab:fastest-settings}).

Some optimizations are incompatible with heterogeneous batching. UMA's merged experts and umas\_fast\_gpu require uniform composition, charge, and spin, while compiling its unmerged implementation fails in FAIRChem. AllScAIP's compiled path pads to a fixed number of systems, exceeding the supported batch size, and TF32 leaves its outputs unchanged. For RAL, varying batch shapes trigger torch.compile recompilation, so we report uncompiled TF32 throughput. For MACE, we enable cuEquivariance where supported. We measure throughput directly using the configurations listed in Table~\ref{tab:fastest-settings}. To account for numerical-precision changes, we evaluate the corresponding changes in force and energy MAE on 5000 identical validation structures for each model. We then apply these paired relative changes to the Figure~\ref{fig:accuracy_vs_speed} MAEs, originally evaluated on 500k validation structures.

\begin{table}[t]
\centering
\caption{
Optimized inference throughput and OMol25 validation accuracy under heterogeneous molecular batching. All models are timed on one NVIDIA H100 using identical mixed-composition batches packed to approximately 6500 atoms. Force and energy MAEs are the Figure~\ref{fig:accuracy_vs_speed} values (500k validation systems), adjusted by the paired relative change from the corresponding precision configuration measured on 5000 identical validation systems. Speedup is the throughput of our model divided by that of the comparison model. $^*$Out of memory at 6500 atoms; throughput measured at the largest fitting batch size (shown in parentheses).
}
\label{tab:fastest-settings}
\small
\resizebox{\linewidth}{!}{%
\begin{tabular}{lrlrrrrl}
\toprule
Model & Params & Training data & Force MAE & Energy MAE & Throughput & Speedup &
Optimized configuration \\
& & & (meV/\AA) & (meV/atom) & (atoms/s) &
(ours/model) & \\
\midrule
Ours (4M) & 16.9M & OMol25 4M & 9.99 & 1.762 & 54,948 & 1.00$\times$ & TF32 \\
Ours (102M) & 16.9M & OMol25 102M & 8.19 & 1.267 & 54,948 & 1.00$\times$ & TF32 \\
\midrule
eSEN-sm-d & 6.3M & OMol25 all & 9.91 & 1.256 & 87,023 & 0.63$\times$ & TF32 + torch.compile \\
eSEN-sm-cons & 6.3M & OMol25 all & 8.35 & 1.016 & 26,826 & 2.05$\times$ & TF32 + torch.compile \\
eSEN-md-d & 50.7M & OMol25 all & 4.75 & 0.750 & 22,455 & 2.45$\times$ & TF32 + torch.compile \\
AllScAIP-md-d & 86.8M & OMol25 all & 5.26 & 0.648 & 9,540 & 5.76$\times$ & FP32$^a$ \\
AllScAIP-md-cons & 86.0M & OMol25 all & 5.80 & 0.652 & 5,930$^*$ (1650) & 9.27$\times$ & TF32$^a$ \\
UMA-s-1.1 & 146.6M & UMA data mix & 9.63 & 0.950 & 4,504 & 12.20$\times$
& TF32$^b$ \\
UMA-s-1.2.1 & 291.5M & UMA data mix & 7.85 & 0.766 & 4,449 & 12.35$\times$ & TF32$^b$ \\
UMA-m-1.1 & 1396.7M & UMA data mix & 5.97 & 0.730 & 2,432$^*$ (812) & 22.59$\times$ & TF32$^b$ \\
MACE-OMol-0-XL & 52.4M & OMol25 all & 10.73 & 1.996 & 2,788 & 19.71$\times$ & TF32, cuEquivariance \\
MACE-POLAR-1-M & 15.2M & OMol25 all & 11.86 & 2.125 & 5,755$^*$ (3250) & 9.55$\times$ & TF32$^c$ \\
\bottomrule
\end{tabular}%
}

\vspace{3pt}
\raggedright\footnotesize
 $^a$TF32 produces identical outputs for AllScAIP; its compiled path requires fixed system-count padding incompatible with the tested batches. $^b$Merged experts and umas\_fast\_gpu require common composition, charge, and spin within a batch; torch.compile fails for the unmerged implementation. $^c$cuEquivariance does not support the POLAR model. Our model is evaluated without compilation because changing batch shapes trigger recompilation.
\end{table}

\paragraph{Speedup discussion.}
The optimized benchmark changes the relative performance of some models. In particular, compiled eSEN-sm-d achieves the highest throughput, processing 87.0k atoms/s compared with 54.9k atoms/s for RAL. Nevertheless, RAL retains a substantial throughput advantage over several other architectures in the tested workload: 2.05$\times$ over eSEN-sm-cons, 2.45$\times$ over eSEN-md-d, 5.76$\times$ over AllScAIP-md-d, and more than 12$\times$ over the tested UMA small models.

\end{document}